\documentclass[11pt]{article}

\usepackage[preprint]{acl}

\usepackage{times}
\usepackage{latexsym}
\usepackage[T1]{fontenc}
\usepackage[utf8]{inputenc}
\usepackage{microtype}
\usepackage{inconsolata}
\usepackage{graphicx}
\usepackage{amsmath}
\usepackage{amssymb}
\usepackage{booktabs}
\usepackage{multirow}
\usepackage{array}
\usepackage{enumitem}
\usepackage{xcolor}
\usepackage{algorithm}
\usepackage{algorithmic}

\newcommand{\wpname}{\textsc{WitnessPlay}}
\newcommand{\wporacle}{\textsc{WitnessPlay-Oracle}}

\newcommand{\mutsynth}{\textsc{MutantSynth}}
\newcommand{\slipcfm}{\textsc{SlipCFM}}

\title{\wpname{}: Autonomous Counterfactual Discovery\\Outperforms Frontier Judges in Reasoning RLVR}

\author{Swapnil Parekh \\
  Intuit \\
  \texttt{swapnil\_parekh@intuit.com}}

\begin{document}
\maketitle

\begin{abstract}
Post-training open-weight large language models (LLMs) with Reinforcement Learning with Verifiable Rewards (RLVR) is bottlenecked by static, human-curated training sets that quickly become too easy, waste training rollouts on uninformative prompts, and miss a model's remaining reasoning blind spots. Self-play offers a scalable alternative by generating new verifiable tasks automatically, yet existing diagnosis-guided curricula rely on natural-language LLM judges to explain model mistakes. Across eight benchmark settings, we find that verbal error attribution degrades sharply as rule complexity grows: frontier judges (\texttt{GPT-5.1} and \texttt{Claude Sonnet 4.6}) reach 93\%--94\% agreement on simple synthetic schemas yet fall to 16\%--57\% on complex real-world rules, even when shown full chain-of-thought reasoning traces. We introduce \textbf{Autonomous \wpname{}}, an optimizer-agnostic self-play framework that replaces prose judges and hand-written bug catalogs with counterfactual program mutation of an executable verifier. Starting from an empty fault library, \wpname{} toggles semantic switches inside the verifier to identify which rule perturbations reproduce a model's wrong answers, estimates predictive fault probabilities with a slip-inclusive mixture model, and synthesizes label-balanced tasks on unseen specifications without live screening. Across \textbf{185 trained open-weight policies} spanning five rule-reasoning domains, two model families (\texttt{Qwen3} and \texttt{DeepSeek-R1-Llama}), and both direct and chain-of-thought reasoning modes, \wpname{} raises six-setting real-world accuracy from 69.2\% to \textbf{81.5\%} (and up to \textbf{93.3\%} with extended reasoning), beats frontier-judge curricula, cuts rollout waste in every setting, and induces verifiable mid-trace self-correction.
\end{abstract}

\section{Introduction}

Reinforcement Learning with Verifiable Rewards (RLVR) has enabled open-weight large language models (LLMs) to acquire strong reasoning skills directly from automated pass/fail checks \citep{shao-etal-2024-deepseekmath,deepseek-ai-2025-r1}. Scaling post-training beyond fixed benchmarks, however, hits a data bottleneck: static, human-curated sets quickly saturate on easy prompts while leaving systematic rule-application errors under-practiced, motivating \textbf{autonomous self-play task generation}.

\begin{figure*}[t]
    \centering
    \includegraphics[width=0.77\textwidth]{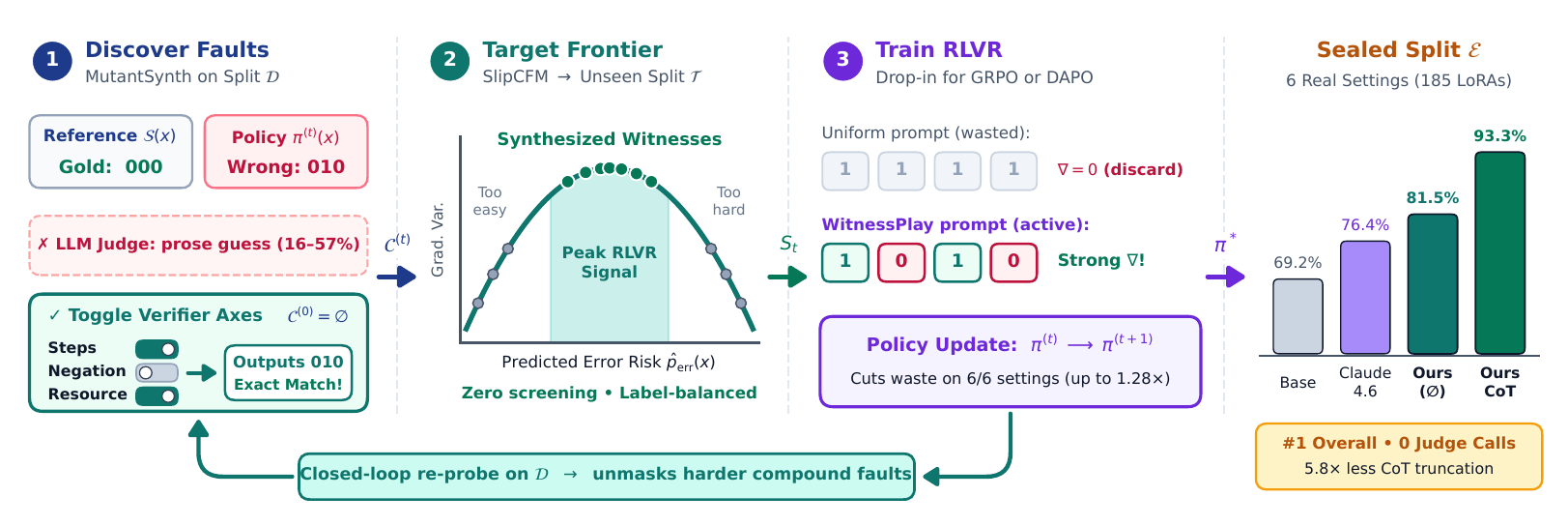}
    \caption{\textbf{Overview of Autonomous \wpname{}.} \textbf{(1)~Discover Faults:} Starting with no hand-written bug list, \mutsynth{} flips semantic switches in the executable verifier on CPU to match wrong answers deterministically. \textbf{(2)~Target Frontier:} A calibrated fault model predicts error risk on unseen training specifications and synthesizes balanced tasks near 50\% error rate without live screening. \textbf{(3)~Train and Verify:} Informative mixed-reward groups drive standard reinforcement learning updates with less waste before held-out evaluation.}
    \label{fig:hero}
\end{figure*}

Three research threads converge here. Self-play methods such as SPIN \citep{chen-etal-2024-spin}, Absolute Zero \citep{zhao-etal-2025-absolutezero}, SPIRAL \citep{liu-etal-2025-spiral}, and R-Zero \citep{huang-etal-2025-rzero} co-evolve verifiable tasks and solvers. Outcome-only optimizers, notably Group Relative Policy Optimization (GRPO; \citealp{shao-etal-2024-deepseekmath}) and Decoupled Clip and Dynamic Sampling Policy Optimization (DAPO; \citealp{yu-etal-2025-dapo}), convert binary outcomes into group-normalized updates. Meanwhile, diagnosis-guided self-evolution \citep{wei-etal-2026-diagevo,han-etal-2026-counterfactual} asks natural-language LLM judges \citep{zheng-etal-2023-judging} to diagnose mistakes and guide training.

In specification-driven domains like cloud access-control auditing and systems biology, these methods face a \emph{two-sided curriculum bottleneck}. On the optimization side, binary group rewards give zero gradient whenever all sampled completions pass or all fail \citep{liu-etal-2025-drgrpo}, discarding half to three-quarters of uniform rollouts. On the diagnostic side, verbal LLM judges suffer \textbf{persistent attribution degradation}: frontier models excel on simple synthetic schemas yet struggle to pinpoint operative rule failures on real multi-rule policies and biological networks, even with full chain-of-thought traces.

Our core hypothesis is that whenever a domain provides an executable verifier, error diagnosis should be \emph{counterfactual and executable} rather than verbal. Drawing on procedural bug modeling \citep{brown-burton-1978-diagnostic} and software mutation testing \citep{demillo-etal-1978-hints,jia-harman-2011-mutation}, we invert mutation testing into a self-play task generator: we perturb semantic switches inside the verifier itself and identify which perturbed interpreters reproduce the solver's exact errors. Because these perturbations index domain rule semantics rather than surface text, their predictive error profiles transfer directly to unseen specifications without hand-written catalogs or live screening.

We instantiate this idea in \textbf{Autonomous \wpname{}} (Figure~\ref{fig:hero}), starting cold from an empty fault library and a parameterized verifier. Our contributions are:
\begin{itemize}[leftmargin=1.1em,itemsep=0.2pt,topsep=1pt]
    \item \textbf{Verbal Judge Audit (Section~\ref{sec:diag_results}):} Across two synthetic and six real-world settings, we show open and frontier judges degrade sharply on complex multi-rule errors, even with chain-of-thought traces.
    \item \textbf{Counterfactual Self-Play (Section~\ref{sec:method}):} We unite statistically gated fault discovery (\mutsynth{}), Expectation--Maximization fault-odds calibration (\slipcfm{}), label-balanced witness synthesis, and mechanistic evaluation.
    \item \textbf{Controlled and Open-Weight Validation (Sections~\ref{sec:rlvr_results}--\ref{sec:mechanistic}):} Across 185 policies (five domains, two model families, two optimizers, direct and chain-of-thought modes), we beat frontier judges, cut rollout waste, isolate synthesis, startup cost, and multi-round tradeoffs, and verify targeted witness-class gains and self-correction.
\end{itemize}

\begin{table*}[t]
\centering
\footnotesize
\setlength{\tabcolsep}{3.5pt}
\renewcommand{\arraystretch}{1.02}
\resizebox{\textwidth}{!}{%
\begin{tabular}{lp{6.8cm}cccc}
\toprule
\textbf{Domain} & \textbf{Source and Task Description} & \textbf{Families ($\mathcal{D}/\mathcal{T}/\mathcal{E}$)} & \textbf{Tasks/Split} & \textbf{Classes} & \textbf{Oracle Ops} \\
\midrule
\textbf{Production AWS Policies} & \textbf{Real:} 30 public cloud policies (15 service-control, 15 access-control); 7 switches & 10 / 10 / 10 & 240 & 3 & 9 \\
\textbf{Published Bio Networks} & \textbf{Real:} 30 peer-reviewed Boolean gene networks; 2-step state & 10 / 10 / 10 & 240 & 8 & 8 \\
\textbf{Structured Bio Networks} & Synthetic 2-step Boolean networks (repressors, knockouts) & 10 / 10 / 10 & 300 & 8 & 7 \\
\textbf{Structured Access Policies} & Synthetic access-control policies (deny rules, negations) & 10 / 10 / 10 & 400 & 3 & 6 \\
\textbf{Policy Selection} & Synthetic multi-tier eligibility rules (judge audit) & 10 / 10 / 10 & 640 & 4 & 10 \\
\bottomrule
\end{tabular}%
}
\caption{\textbf{Five benchmarks with strictly disjoint families ($\mathcal{D}\perp\mathcal{T}\perp\mathcal{E}$, 5,460 tasks; 10 unseen families/split).} Amazon Web Services (AWS) labels are skewed (135 Explicit Allow, 40 Explicit Deny, 65 Implicit Deny on $\mathcal{E}$); Bio spans eight 3-bit states. \wpname{} starts cold (zero operators); Oracle Ops lists expert-authored reference mutants.}
\label{tab:domains}
\end{table*}

\section{Problem Formulation}
\label{sec:problem}

\paragraph{Disjoint Specification Families ($\mathcal{D} \perp \mathcal{T} \perp \mathcal{E}$).}
Each reasoning task $x$ is drawn from a structured specification family $\mathrm{fam}(x) \in \mathcal{F}$, such as an Amazon Web Services (AWS) access-control policy document or a peer-reviewed biological gene regulatory network (Table~\ref{tab:domains}), with a deterministic ground-truth answer $y^*(x) = \mathcal{S}(x)$ in a finite label set $\mathcal{Y}$. To prevent surface memorization shortcuts \citep{shao-etal-2026-spurious,yan-etal-2026-spurious-paradox}, we partition each domain's 30 families into three strictly disjoint 10-family splits: a \textbf{Diagnostic split ($\mathcal{D}$)} used solely to observe errors and fit fault models, an unseen \textbf{Training split ($\mathcal{T}$)} used to synthesize tasks and run reinforcement learning updates, and a \textbf{Sealed Evaluation split ($\mathcal{E}$)} held out completely until final testing.

\paragraph{Training-Phase vs.\ End-to-End Budget.}
Every compared method obeys the same \emph{training-phase} rollout budget $B_{\mathrm{total}} = B_{\mathrm{screen}}(\mathcal{T}) + B_{\mathrm{probe}}(\mathcal{D}) + B_{\mathrm{RL}}(\mathcal{T})$, where live screening on $\mathcal{T}$, mid-training re-probing on $\mathcal{D}$, and zero-variance DAPO discards all deduct from $B_{\mathrm{RL}}(\mathcal{T})$. All diagnostic curricula share one cached pre-training base-model probe on $\mathcal{D}$ ($240{\times}2{=}480$ offline rollouts per base checkpoint, or $992$ end-to-end rollouts for a single fresh job). Primary claims thus address training-phase efficiency conditional on a diagnostic cache, paired with a fresh-job $992$-rollout comparison (Section~\ref{sec:ablations}).

\paragraph{Parameterized Reference Verifier.}
Rather than hand-writing bug catalogs, we assume reference verifier $\mathcal{S} = \mathcal{S}_{\kappa_0}$ exposes a small set of semantic switches $\mathcal{K} = \{k_1,\dots,k_d\}$ (e.g., condition evaluation, absent-key handling, deny precedence, simulation horizon, update order, negation scope). Default $\kappa_0$ defines ground truth; any perturbed setting $\kappa \neq \kappa_0$ yields an executable \emph{mutant} $m_\kappa(x) = \mathcal{S}_\kappa(x)$ running in milliseconds on CPU. Task $x$ is an \emph{active witness} for mutant $c$ if $m_c(x) \neq y^*(x)$, defining $\mathcal{A}(x) = \{c \in \mathcal{C} : m_c(x) \neq y^*(x)\}$. \wpname{} starts cold from $\mathcal{C}^{(0)} = \emptyset$, while 8--9 expert-authored mutants serve only as upper-bound references.

\section{Methodology: Autonomous \wpname{}}
\label{sec:method}

\subsection{Cold-Start Fault Discovery (\mutsynth{})}
\label{sec:mutsynth}

\paragraph{Intuition: Executable Fingerprints.}
In Figure~\ref{fig:hero}~(left), consider CellCollective's ErbB Signaling pathway: genes (\texttt{cAMP}, \texttt{MKPs}, \texttt{Erk}) start at $(1,1,0)$ with fixed inputs $\texttt{PDE4}{=}1$ (inhibitor) and $\texttt{SAPK}{=}1$. Under two-step updates ($\texttt{cAMP}'{=}\neg\texttt{PDE4}$, $\texttt{MKPs}'{=}\texttt{cAMP}$), Step~1 gives $(0,1,0)$ and Step~2 gives gold $y^*(x){=}\texttt{000}$. Each perturbed verifier leaves a distinct fingerprint: stopping at Step~1 outputs \texttt{010}, while dropping negation outputs \texttt{110}, matching wrong answers directly on CPU.

\paragraph{Staged, Statistically Gated Search.}
Starting from $\mathcal{C}^{(0)} = \emptyset$ and diagnostic rollouts $\mathcal{R}_{\mathcal{D}}$ on $\mathcal{D}$, \mutsynth{} runs three stages: two passes exhaust single-switch perturbations before two-switch combinations are proposed on remaining unexplained errors (enforcing simplicity without hand-tuned penalties). Each candidate $m$ enters $\mathcal{C}^{(t)}$ only after passing \textbf{four strict gates} (Appendix~\ref{app:math}): \textbf{(G1)~Non-Degeneracy:} $m(x)\neq y^*(x)$ on $3\%\text{--}80\%$ of $\mathcal{D}$; \textbf{(G2)~Non-Redundancy:} $\le 98\%$ agreement with existing operators; \textbf{(G3)~Witness Skill \& False Discovery Control:} collapsing unexplained errors to one unit per task, we test $m(x_i){=}y_i$ against a gold-blind marginal null via exact Poisson-binomial $p$-values with Benjamini--Hochberg false discovery rate control ($q{=}0.05$; \citealp{benjamini-hochberg-1995-fdr}) and Peirce skill $\ge 0.25$ \citep{peirce-1884-numerical} ($\ge 3$ matches); \textbf{(G4)~Out-of-Family Generalization:} leave-one-family-out cross-validation on $\mathcal{D}$ must lower predictive negative log-likelihood (NLL) under \slipcfm{} by $>0.002$ nats on $\ge 60\%$ of folds. Since Gate~G3 assumes task-level independence under adaptive search, we validate full-pipeline false-discovery control with 400 correlated-null simulations (Section~\ref{sec:diag_results}, Appendix~\ref{app:math}).

\subsection{Fault-Odds Calibration (\slipcfm{})}
\label{sec:cfm}

Once \mutsynth{} identifies candidate faults, we need a calibrated way to predict how likely the current model is to err on \emph{unseen} specifications in $\mathcal{T}$. Our \emph{Slip-Inclusive Conditional Fault Model} (\slipcfm{}) models output probabilities over $\mathcal{Y}$ as a two-component mixture parameterized by non-negative fault odds $\theta_{c,g} \ge 0$ (indexed by fault $c$ and task feature stratum $g(x)$) and a residual slip probability $\varepsilon_{\mathrm{resid}} \in (0,1)$ covering unexplained errors:
\begin{equation}
\small
\begin{aligned}
    P(y = y^*(x) \mid x) &= \frac{1 - \varepsilon_{\mathrm{resid}}}{Z(x)}, \\
    P(y = \ell \neq y^*(x) \mid x) &= \varepsilon_{\mathrm{resid}}\,\psi(\ell \mid x) \\
    &\quad + \frac{1{-}\varepsilon_{\mathrm{resid}}}{Z(x)}\!\!\sum_{c\in\mathcal{A}(x): m_c(x)=\ell}\!\!\theta_{c, g(x)},
\end{aligned}
\label{eq:cfm}
\end{equation}
where $Z(x) = 1 + \sum_{c \in \mathcal{A}(x)} \theta_{c,g(x)}$ normalizes the fault component and $\psi(\ell \mid x)$ is the empirical wrong-label distribution over $\ell \neq y^*(x)$. Because $\theta_c = 0$ contributes zero probability mass, adding an inactive mutant leaves $P(y \mid x)$ completely unchanged, enabling fair likelihood comparisons across libraries of different sizes. Parameters $(\hat{\theta}, \hat{\varepsilon}_{\mathrm{resid}})$ are fitted on CPU in under $20$~ms via monotonic Expectation--Maximization updates with a linear Majorization--Minimization bound (Appendix~\ref{app:math}).

\subsection{Balanced Frontier Witness Synthesis}
\label{sec:synthesis}

Because $\hat{\theta}$ scores executable rule switches rather than surface text, it transfers zero-shot to unseen specifications in $\mathcal{T}$ with zero live screening rollouts. On each training family in $\mathcal{T}$, a syntax-only CPU generator samples 96 fresh candidate inputs (valid cloud requests matching policy syntax on AWS; binary initial states and single-gene knockouts or activations on biological networks). Running $\mathcal{S}$ and $\mathcal{C}^{(t)}$ on CPU labels every candidate with its exact answer $y^*(x)$, active faults $\mathcal{A}(x)$, predicted error probability $\hat{p}_{\mathrm{err}}(x) = 1 - P(y^*(x) \mid x)$, and expected binary reward variance:
\begin{equation}
    v(x) = 4\,\hat{p}_{\mathrm{err}}(x)\bigl(1 - \hat{p}_{\mathrm{err}}(x)\bigr) \in [0, 1].
    \label{eq:variance}
\end{equation}
Reward variance $v(x)$ peaks at $\hat{p}_{\mathrm{err}}(x) = 0.5$, where group-relative reinforcement learning updates provide the strongest non-zero learning signal \citep{yu-etal-2025-dapo}.

To preserve rare answer classes and avoid overfitting when discovered faults explain only part of a model's mistakes, \wpname{} applies three safeguards: \textbf{Gold-Label Quotas} retain $\ge 90\%$ of unbiased answer-class proportions while favoring multi-fault witnesses ($|\mathcal{A}(x)| \ge 2$); a \textbf{Coverage-Gated Hybrid Pool} blends synthesized tasks with real $\mathcal{T}$ tasks in proportion to diagnostic coverage on $\mathcal{D}$ (51\% synthetic on AWS 8B; 25\% on AWS 4B); and \textbf{Frontier Diversity Selection} greedily builds batch $S_t \subset \mathcal{P}_t$ via
\begin{equation}
    \small
    \mathrm{score}(x \mid S) = \frac{v(x)^2}{\sqrt{1{+}n_{\mathrm{fam}}}} \sum_{c \in \mathcal{A}(x)} \frac{\log(1{+}\hat{\theta}_{c,g})}{\sqrt{1{+}n_c}},
    \label{eq:score}
\end{equation}
where $n_{\mathrm{fam}}$ and $n_c$ count chosen prompts from $x$'s family and fault $c$, paired with an exploration floor $\alpha_{\mathrm{exp}} = \operatorname{clip}(\max(0.20,\hat{\varepsilon}_{\mathrm{resid}}),0.20,0.50)$.

\subsection{Optimizer-Agnostic Reinforcement Learning}
\label{sec:closedloop}

\wpname{} plugs directly into standard outcome-verified optimizers (Algorithm~\ref{alg:witnessplay}). \textbf{Stabilized GRPO} \citep{shao-etal-2024-deepseekmath} applies Kullback--Leibler (KL) regularization ($\beta{=}0.04$), gradient clipping ($0.5$), and final-round cosine decay for low seed variance. \textbf{DAPO} \citep{yu-etal-2025-dapo} uses asymmetric ratio clipping ($\epsilon_{\mathrm{low}}{=}0.20, \epsilon_{\mathrm{high}}{=}0.28$), token-level loss, zero KL penalty ($\beta{=}0.0$), and Dynamic Sampling that discards every group whose four completions all pass or all fail. Headline \wpname{}+DAPO runs execute one round ($R{=}1, B_{\mathrm{probe}}{=}0$), devoting all 512 rollouts to Dynamic Sampling near $\hat{p}_{\mathrm{err}}(x){\approx}0.5$. Multi-round GRPO ($R\in\{2,3\}$) optionally deducts 60 rollouts between rounds to re-probe 30 $\mathcal{D}$ witnesses, re-run \mutsynth{}, and update fault odds via exponential smoothing ($\alpha_{\mathrm{eff}}{=}0.65\,n_{\mathrm{err}}/(n_{\mathrm{err}}{+}4)$); Section~\ref{sec:ablations} tests whether re-probing pays back this cost at short horizons.

\subsection{Mechanistic and Diagnostic Evaluation}
\label{sec:mech_method}

Aggregate accuracy alone cannot separate rule mastery from surface shortcuts \citep{shao-etal-2026-spurious}. We therefore pair sealed accuracy with three mechanistic diagnostics on $\mathcal{E}$: \textbf{(1)~Witness-Class Gains:} stratifying test tasks by active mutant ($m_c(x)\neq y^*(x)$) to verify whether accuracy gains peak on the switches discovered by \mutsynth{}; \textbf{(2)~Cross-Fault Specificity Matrix:} training policies on a single fault $i$ and evaluating on fault $j$ to measure diagonal specificity $\Delta_{\mathrm{diag}} = \frac{1}{2}(M_{11}{+}M_{22}) - \frac{1}{2}(M_{12}{+}M_{21}) > 0$; and \textbf{(3)~Paired Trace Audit:} inspecting pre- and post-training chain-of-thought traces on unseen specs to verify explicit self-correction on previously missed guards.

\begin{algorithm}[t]
\caption{Optimizer-Agnostic Autonomous \wpname{}}
\label{alg:witnessplay}
\small
\begin{algorithmic}[1]
\REQUIRE Base policy $\pi_{\theta^{(0)}}$, disjoint splits $\mathcal{D}\perp\mathcal{T}\perp\mathcal{E}$, parameterized verifier $\mathcal{S}_\kappa$, budget $B_{\mathrm{total}}$, rounds $R$, optimizer $\mathrm{RL}\in\{\mathrm{GRPO},\mathrm{DAPO}\}$.
\STATE Start cold with $\mathcal{C}^{(0)} \gets \emptyset$; collect base rollouts $\mathcal{R}_{\mathcal{D}}^{(0)}$ on $\mathcal{D}$.
\FOR{round $t = 0, \dots, R-1$}
    \STATE Run \mutsynth{} (single-$\to$two-switch, Gates G1--G4) on $\mathcal{R}_{\mathcal{D}}^{(t)}$ to expand $\mathcal{C}^{(t)}$.
    \STATE Fit \slipcfm{} on $\mathcal{D}$ (Eq.~\ref{eq:cfm}) for fault odds $\hat{\theta}^{(t)}$, slip rate $\hat{\varepsilon}_{\mathrm{resid}}^{(t)}$, and predicted variance $v(x)$.
    \STATE Synthesize balanced hybrid pool $\mathcal{P}_t$ on unseen $\mathcal{T}$; choose batch $S_t$ via Eq.~\eqref{eq:score} and exploration floor $\alpha_{\mathrm{exp}}$.
    \STATE Update $\pi_{\theta^{(t)}} \to \pi_{\theta^{(t+1)}}$ using $\mathrm{RL}$ on $S_t$ with binary 0/1 verifier rewards.
    \IF{$t < R - 1$}
        \STATE Re-probe 30 stratified $\mathcal{D}$ tasks ($k{=}2$, from $B_{\mathrm{total}}$) to gather $\mathcal{R}_{\mathcal{D}}^{(t+1)}$.
    \ENDIF
\ENDFOR
\RETURN Trained policy $\pi_{\theta^{(R)}}$ for sealed evaluation on $\mathcal{E}$.
\end{algorithmic}
\end{algorithm}

\begin{figure*}[t]
    \centering
    \includegraphics[width=0.70\textwidth]{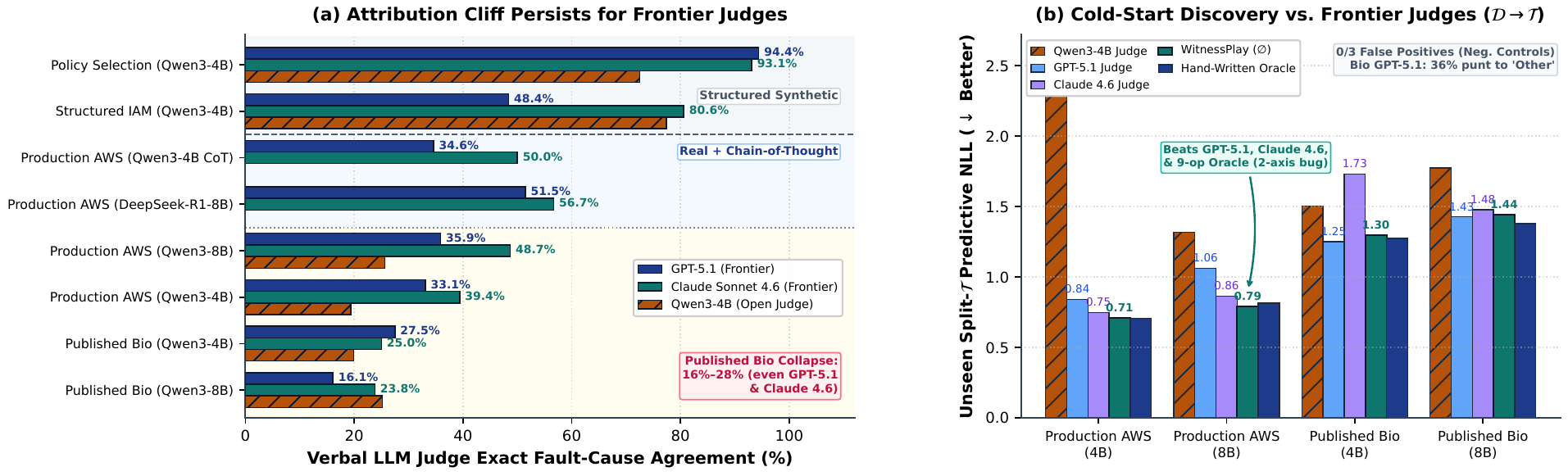}
    \caption{\textbf{Verbal judge attribution versus cold-start \mutsynth{}+\slipcfm{}.} \textbf{(a)} Frontier judges drop from 93\%--94\% exact agreement on simple Policy Selection to 33\%--57\% on official AWS policies (even with chain-of-thought traces) and 16\%--28\% on biological networks. \textbf{(b)} Zero-shot on unseen $\mathcal{T}$, cold-start discovery achieves lower predictive negative log-likelihood than both frontier judges and even the 9-operator oracle on AWS 8B (0.794 vs.\ 0.814).}
    \label{fig:attribution}
\end{figure*}

\section{Experimental Setup}
\label{sec:setup}

Our setup tests four questions on strictly unseen specifications: \textbf{(Q1)}~Do verbal LLM judges reliably diagnose multi-rule errors? \textbf{(Q2)}~Does cold-start \wpname{} beat uniform RLVR and frontier-judge curricula under matched budgets? \textbf{(Q3)}~How much gain comes from balanced synthesis vs.\ executable witness targeting, learned priorities, startup probing, and multi-round updates? \textbf{(Q4)}~Do gains concentrate on discovered fault classes?

\paragraph{Benchmarks and Datasets.}
We evaluate five rule-reasoning domains totaling \textbf{5,460 tasks across 150 disjoint families} (30 families/domain, split 10/10/10 across $\mathcal{D}/\mathcal{T}/\mathcal{E}$; Table~\ref{tab:domains}, Appendix~\ref{app:provenance}). Two unmodified real-world domains anchor our study: \textbf{Production AWS Cloud Policies} (30 public JavaScript Object Notation [JSON] documents: 15 AWS Organizations Service Control Policies [SCPs] with a baseline Allow policy for three-way evaluation, plus 15 Managed Identity and Access Management [IAM] policies; 240/split; 7 switches; labels \texttt{Explicit Allow}, \texttt{Explicit Deny}, \texttt{Implicit Deny}) and \textbf{Published Biological Networks} (30 peer-reviewed CellCollective/Biodivine Boolean gene regulatory networks [GRNs]; \citealp{helikar-etal-2012-cellcollective,pastva-etal-2023-bbm}; 240/split; 7 switches; 2-step synchronous 3-bit states \texttt{000}--\texttt{111} under knockouts/activations). Three synthetic domains (\textbf{Structured Bio}, 300/split; \textbf{Structured IAM}, 400/split; \textbf{Policy Selection}, 640/split) isolate judge accuracy and cross-fault transfer.

\paragraph{Models, Baselines, and Fair Controls.}
We test three open-weight regimes: \texttt{Qwen3-4B} and \texttt{Qwen3-8B} \citep{yang-etal-2025-qwen3} in direct mode (768 tokens), cross-family \texttt{DeepSeek-R1-Distill-Llama-8B} \citep{grattafiori-etal-2024-llama3,deepseek-ai-2025-r1} with native chain-of-thought (CoT) reasoning (1,024 tokens), and \texttt{Qwen3-4B} in extended CoT mode (1,536 tokens). All \textbf{185 policies} use Low-Rank Adaptation (LoRA, $r{=}16, \alpha{=}32$; \citealp{hu-etal-2022-lora}), fail-closed 0/1 verifiers, and matched training-phase budgets ($B_{\mathrm{total}}{=}512$ real; $384$ synthetic; Appendix~\ref{app:hyper}). Within each optimizer, all methods share identical base weights, splits, and budgets: \textbf{Uniform Random GRPO} \citep{shao-etal-2024-deepseekmath}, \textbf{Uniform DAPO} \citep{yu-etal-2025-dapo}, \textbf{Target-Screened GRPO} (spending $B_{\mathrm{total}}/2$ live-probing $\mathcal{T}$), \textbf{Three-Judge \texttt{DiagEvo}-Style} curricula (adapted from \citealp{wei-etal-2026-diagevo} using open \texttt{Qwen3-4B} and frontier \texttt{GPT-5.1} and \texttt{Claude Sonnet 4.6} with identical failures, traces, and taxonomy), and a \textbf{Hand-Written Oracle} (8--9 expert mutants).

\paragraph{Metrics and Uncertainty.}
On sealed $\mathcal{E}$ ($k{=}2$ rollouts/task; 480/policy on real domains), we report: \textbf{(1)~Exact Accuracy (\%)} (gains in percentage points [pp]); \textbf{(2)~Unweighted Macro-F1 (\%)} across all classes; \textbf{(3)~Predictive NLL} on unseen $\mathcal{T}$ (lower is better); \textbf{(4)~Exact Attribution Agreement (\%)} with deterministic mutant witnesses; \textbf{(5)~Zero-Variance Discard Rate (\%)} in DAPO (fraction of all-0/all-1 groups dropped); and \textbf{(6)~Separated Uncertainty}: \textbf{test-family 95\% confidence intervals (CIs)} via a 20-unique-family correlated cluster bootstrap (10,000 replicates resampling the 10 AWS and 10 biological families jointly across models; \citealp{efron-tibshirani-1994-bootstrap}), kept distinct from \textbf{training-seed standard deviation (SD, $\pm$)}.

\section{Experimental Results}
\label{sec:results}

\subsection{Verbal Attribution Degradation and Discovery}
\label{sec:diag_results}

\begin{table}[t]
\centering
\scriptsize
\setlength{\tabcolsep}{3pt}
\renewcommand{\arraystretch}{1.13}
\resizebox{\columnwidth}{!}{%
\begin{tabular}{lccccc}
\toprule
\textbf{Setting} & \textbf{Qwen3-4B} & \textbf{GPT-5.1} & \textbf{Claude 4.6} & \textbf{Ours ($\emptyset$)} & \textbf{Oracle} \\
 & \textbf{NLL / Agree} & \textbf{NLL / Agree} & \textbf{NLL / Agree} & \textbf{NLL (Ops)} & \textbf{NLL} \\
\midrule
AWS 4B & 2.29 / 19.4\% & 0.84 / 33.1\% & 0.75 / 39.4\% & \textbf{0.71} (1$^\star$) & 0.71 \\
AWS 8B & 1.32 / 25.6\% & 1.06 / 35.9\% & 0.87 / 48.7\% & \textbf{0.79} (1$^\star$) & 0.81 \\
Bio 4B & 1.51 / 19.9\% & 1.25 / 27.5\% & 1.73 / 25.0\% & \textbf{1.30} (7) & 1.27 \\
Bio 8B & 1.78 / 25.2\% & 1.43 / 16.1\% & 1.48 / 23.8\% & \textbf{1.44} (7) & 1.38 \\
\midrule
\multicolumn{6}{c}{\emph{AWS CoT Agreement:} DeepSeek-R1 51.5\%/56.7\% | Qwen3-4B 34.6\%/50.0\%} \\
\bottomrule
\end{tabular}%
}
\caption{\textbf{Verbal judge attribution versus cold-start \mutsynth{}+\slipcfm{} on unseen $\mathcal{T}$ ($\mathcal{D}\to\mathcal{T}$).} Frontier judges drop to 16.1\%--27.5\% agreement on biological networks and 33.1\%--56.7\% on official AWS. $^\star$\mutsynth{} discovers 1 single-switch operator on AWS 4B (plus a 2-switch compound fault in Round~1) and novel 2-switch operators on AWS 8B and CoT, beating both frontier judges on 4/4 AWS settings (Appendix~\ref{app:frontier}).}
\label{tab:coldstart_nll}
\end{table}

\begin{table*}[t]
\centering
\footnotesize
\setlength{\tabcolsep}{4.3pt}
\renewcommand{\arraystretch}{1.10}
\resizebox{\textwidth}{!}{%
\begin{tabular}{lccccccc}
\toprule
\textbf{Method (Training Budget $B_{\mathrm{total}} = 512$)} & \textbf{Seeds} & \textbf{AWS 4B} & \textbf{AWS 8B} & \textbf{Bio 4B} & \textbf{Bio 8B} & \textbf{4-Bench Mean} & \textbf{20-Family $\Delta$ vs.\ Ours} \\
\midrule
Base Model & n/a & 70.21 & 81.88 & 62.08 & 56.46 & 67.66 & +11.32 / +11.35$^\dagger$ \\
\texttt{DiagEvo}-Style (\texttt{Qwen3-4B}) & 1--2 & 71.04 & 81.04 & 73.02 & 67.19 & 73.07 & \textbf{+5.90 / +5.94}$^\dagger$ \\
\texttt{DiagEvo}-Style (\texttt{Claude 4.6}) & 2 & 74.17 {\scriptsize($\pm$3.2)} & 85.62 {\scriptsize($\pm$3.8)} & 75.52 {\scriptsize($\pm$1.3)} & 66.88 {\scriptsize($\pm$3.0)} & 75.55 & \textbf{+3.43 / +3.46}$^\dagger$ \\
Target-Screened (Live $\mathcal{T}$ Screen) & 1--2 & 74.58 & 84.79 & 71.67 & 77.29 & 77.08 & \textbf{+1.89 / +1.93}$^\dagger$ \\
Uniform Random GRPO & 2--3 & 75.21 {\scriptsize($\pm$0.7)} & 86.81 {\scriptsize($\pm$2.2)} & 74.69 {\scriptsize($\pm$1.0)} & 74.27 {\scriptsize($\pm$0.4)} & 77.75 & +1.23 / +1.27 \\
\texttt{DiagEvo}-Style (\texttt{GPT-5.1}) & 2 & 74.90 {\scriptsize($\pm$0.2)} & 87.19 {\scriptsize($\pm$2.8)} & 76.46 {\scriptsize($\pm$0.3)} & 76.98 {\scriptsize($\pm$1.6)} & 78.88 & +0.10 / +0.13 {\scriptsize(\textbf{+1.81}$^\dagger$ 5-set)} \\
\midrule
\textbf{\wpname{} Unified GRPO ($\emptyset$)} & \textbf{3} & 74.17 {\scriptsize($\pm$0.6)} & \underline{87.57} {\scriptsize($\pm$1.7)} & 76.32 {\scriptsize($\pm$1.0)} & 77.85 {\scriptsize($\pm$2.6)} & \textbf{78.98} & \emph{0/12 collapses, tight SD} \\
\textbf{\wpname{}+DAPO ($\emptyset$)} & \textbf{3} & 74.58 {\scriptsize($\pm$2.7)} & 87.43 {\scriptsize($\pm$0.6)} & \textbf{76.53} {\scriptsize($\pm$9.2)} & 77.50 {\scriptsize($\pm$10.5)} & \textbf{79.01} & \textbf{\#1 Overall (81.53\%, 6 settings)} \\
Uniform DAPO \citep{yu-etal-2025-dapo} & 3 & \textbf{75.56} {\scriptsize($\pm$2.6)} & 87.29 {\scriptsize($\pm$3.0)} & 76.32 {\scriptsize($\pm$3.7)} & \underline{79.10} {\scriptsize($\pm$4.5)} & 79.57 & $-$0.56 {\scriptsize$[-2.0,+0.9]$} \\
Hand-Written Oracle (8--9 Ops) & 2--3 & \underline{75.28} {\scriptsize($\pm$3.0)} & \textbf{89.44} {\scriptsize($\pm$0.9)} & 75.21 {\scriptsize($\pm$1.2)} & \textbf{79.69} {\scriptsize($\pm$1.9)} & \textbf{79.91} & $-$0.93 {\scriptsize$[-2.3,+0.5]$} \\
\bottomrule
\end{tabular}%
}
\caption{\textbf{Equal-budget ($B_{\mathrm{total}} = 512$) sealed split-$\mathcal{E}$ accuracy (\%) on the four direct-answer real-world benchmarks.} Right column shows strict 20-unique-family correlated cluster bootstrap gains of \textbf{Unified GRPO / \wpname{}+DAPO} ($^\dagger$95\% CI strictly $>0$; training-seed SD in parentheses; per-seed records in Appendix~\ref{app:per_seed}). Including the two CoT settings (Table~\ref{tab:cross_family}), \wpname{}+DAPO ranks \textbf{\#1 overall at 81.53\%} (+1.81~pp$^\dagger$ $[+0.35,+3.26]$ vs.\ \texttt{GPT-5.1}, +5.09~pp$^\dagger$ vs.\ \texttt{Claude 4.6}, +3.83~pp$^\dagger$ vs.\ Random).}
\label{tab:master_auto}
\end{table*}

Figure~\ref{fig:attribution} and Table~\ref{tab:coldstart_nll} answer \textbf{Q1} across all eight audited settings (full breakdown in Appendix~\ref{app:frontier}). Frontier \texttt{GPT-5.1} and \texttt{Claude 4.6} reach \textbf{94.4\%} and \textbf{93.1\%} agreement on simple synthetic Policy Selection, yet degrade steeply as rules interact: \texttt{GPT-5.1} drops to 48.4\% on synthetic Structured IAM, both fall to \textbf{33.1\%--56.7\%} on official AWS policies (even with full CoT traces), and both drop to \textbf{16.1\%--27.5\%} on published biological networks.

Qualitative audits explain why verbal NLL can mislead: on Published Bio 8B, \texttt{GPT-5.1} assigns \textbf{36.4\%} (52/143) and \texttt{Claude 4.6} assigns \textbf{34.3\%} (49/143) of errors to ``Residual Other'' despite unique deterministic witnesses. Inflating residual mass mimics smoothing on biology, whereas on official AWS cold-start \mutsynth{} beats both frontier judges on \textbf{4/4 settings}, and beats the 9-operator oracle on AWS 8B (\textbf{0.794} vs.\ 0.814) and \texttt{DeepSeek-R1} (\textbf{1.025} vs.\ 1.042). Under 400 correlated-null audits (Appendix~\ref{app:math}), \mutsynth{} admits \textbf{0/200} false operators on family permutations and only \textbf{3/200 (1.5\%)} family-wise error rate under strong within-family correlation (intra-class correlation $0.33$).

\subsection{Equal-Budget RLVR Across Real-World Benchmarks}
\label{sec:rlvr_results}

\begin{figure*}[t]
    \centering
    \includegraphics[width=0.68\textwidth]{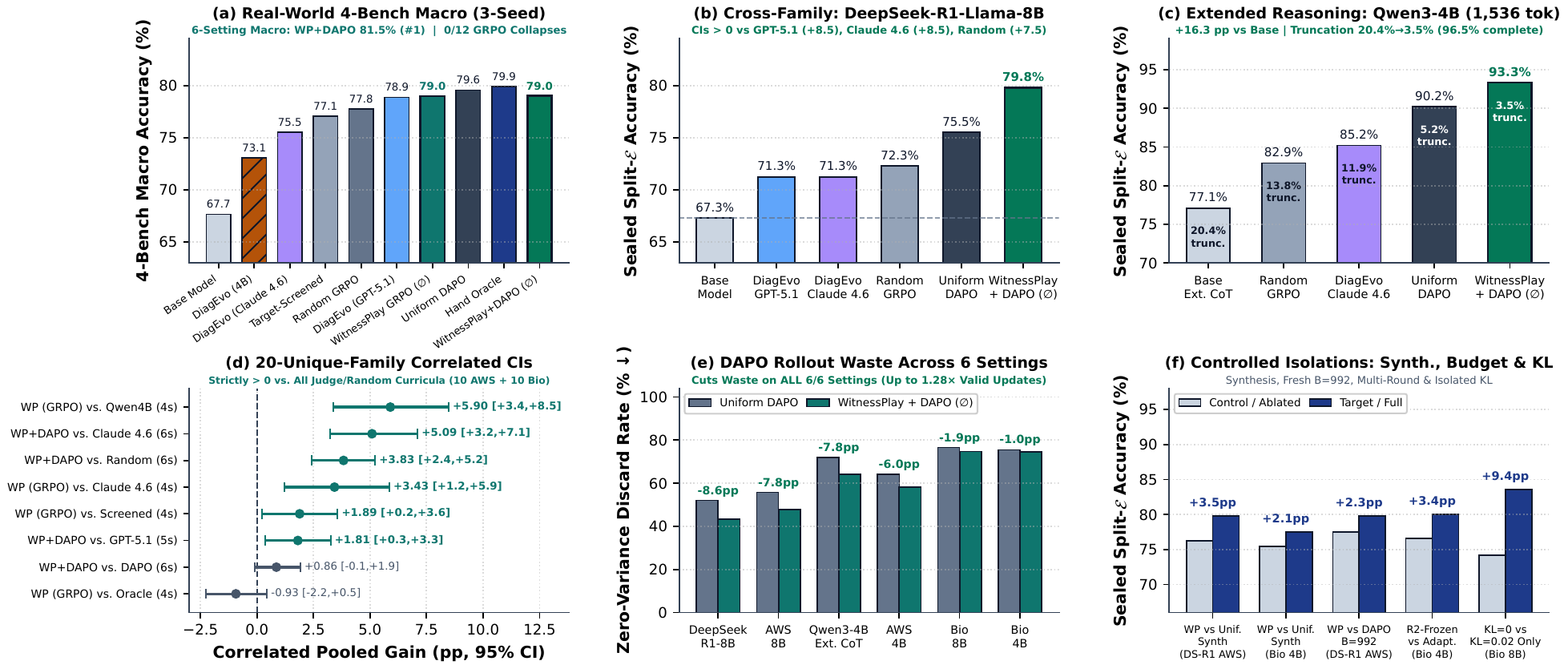}
    \caption{\textbf{Multi-architecture, optimizer-agnostic RLVR results ($B_{\mathrm{total}} = 512$, sealed $\mathcal{E}$).} \textbf{(a)} Four-benchmark direct accuracy. \textbf{(b--c)} \texttt{DeepSeek-R1} and \texttt{Qwen3-4B} extended CoT gains. \textbf{(d)} Strict 20-unique-family correlated 95\% CIs (strictly $>0$ vs.\ all verbal judges, Screened, and 6-setting Random; matching Oracle). \textbf{(e)} DAPO discard reductions on all 6/6 settings. \textbf{(f)} Controlled component isolations.}
    \label{fig:rlvr_gains}
\end{figure*}

Table~\ref{tab:master_auto} and Figure~\ref{fig:rlvr_gains}(a,d) answer \textbf{Q2} on sealed split $\mathcal{E}$.

\paragraph{Cold-Start Discovery Outperforms Verbal Judges.}
Using one cold-start recipe across three seeds per benchmark, \textbf{\wpname{} Unified GRPO} reaches \textbf{78.98\%} (+11.32~pp over base, zero collapses across 12 runs) and \textbf{\wpname{}+DAPO} reaches \textbf{79.01\%} (+11.35~pp, 5$\times$ lower seed SD than Uniform DAPO on AWS 8B: $\pm$0.6 vs.\ $\pm$3.0~pp). Under the strict 20-unique-family bootstrap, Unified GRPO has strictly positive 95\% CIs over \texttt{Qwen3-4B} (\textbf{+5.90~pp} $[+3.38,+8.48]$), \texttt{Claude 4.6} (\textbf{+3.43~pp} $[+1.21,+5.86]$), and Target-Screened (\textbf{+1.89~pp} $[+0.22,+3.57]$), while statistically matching the 8--9 operator oracle ($-$0.93~pp $[-2.25,+0.45]$). Direct AWS 4B saturates near 74--76\% (oracle 75.28\%), whereas enabling extended CoT lifts \wpname{}+DAPO to \textbf{93.33\%} (Table~\ref{tab:cross_family}). Across all six real settings, \textbf{\wpname{}+DAPO ranks \#1 at 81.53\%}, beating \texttt{Claude 4.6} (\textbf{+5.09~pp} $[+3.22,+7.11]$), Random (\textbf{+3.83~pp} $[+2.41,+5.23]$), and \texttt{GPT-5.1} across five shared settings (\textbf{+1.81~pp} $[+0.35,+3.26]$; +2.82~pp $[+0.82,+4.85]$ on AWS).

\begin{table*}[t]
\centering
\footnotesize
\setlength{\tabcolsep}{4.3pt}
\renewcommand{\arraystretch}{1.03}
\resizebox{\textwidth}{!}{%
\begin{tabular}{llcccccc}
\toprule
\textbf{Model Regime (Official AWS, $B = 512$)} & \textbf{Method (Seeds)} & \textbf{Acc (\%)} & \textbf{Macro-F1} & \textbf{Truncated} & \textbf{Completed} & \textbf{Discards} & \textbf{Valid Updates} \\
\midrule
\multirow{6}{*}{\shortstack[l]{\textbf{DeepSeek-R1-Llama-8B}\\(Llama-3.1, 1,024 tokens)}}
& Base Model (2,075 median chars) & 67.29 & 68.0 & 6.04\% & 90.4\% & n/a & n/a \\
& \texttt{DiagEvo}-Style (\texttt{GPT-5.1}) (2) & 71.25 {\scriptsize($\pm$1.5)} & 71.8 & 6.25\% & 93.5\% & n/a & n/a \\
& \texttt{DiagEvo}-Style (\texttt{Claude 4.6}) (1) & 71.25 & 70.5 & 5.21\% & 93.5\% & n/a & n/a \\
& Uniform Random GRPO (1) & 72.29 & 71.8 & 5.00\% & 94.8\% & n/a & n/a \\
& Uniform DAPO (2) & 75.52 {\scriptsize($\pm$0.2)} & 74.3 & 2.60\% & 97.4\% & 52.0\% & 31.0 \\
& \textbf{\wpname{}+DAPO ($\emptyset$, 2)} & \textbf{79.79} {\scriptsize($\pm$2.7)} & \textbf{77.2} & \textbf{2.50\%} & \textbf{97.5\%} & \textbf{43.4\%} & \textbf{36.5 (1.18$\times$)} \\
\midrule
\multirow{5}{*}{\shortstack[l]{\textbf{Qwen3-4B (Extended CoT)}\\(1,536 tokens)}}
& Base Model (2,935 median chars) & 77.08 & 85.6 & 20.42\% & 79.6\% & n/a & n/a \\
& Uniform Random GRPO (1) & 82.92 & 88.5 & 13.75\% & 86.2\% & n/a & n/a \\
& \texttt{DiagEvo}-Style (\texttt{Claude 4.6}) (1) & 85.21 & 90.2 & 11.88\% & 88.1\% & n/a & n/a \\
& Uniform DAPO (1) & 90.21 & 93.3 & 5.21\% & 94.8\% & 71.9\% & 18.0 \\
& \textbf{\wpname{}+DAPO ($\emptyset$, 1)} & \textbf{93.33} & \textbf{95.0} & \textbf{3.54\%} & \textbf{96.5\%} & \textbf{64.1\%} & \textbf{23.0 (1.28$\times$)} \\
\bottomrule
\end{tabular}%
}
\caption{\textbf{Cross-family (\texttt{DeepSeek-R1-Llama-8B}) and extended CoT (\texttt{Qwen3-4B}) results on sealed official AWS ($\mathcal{E}$, $B_{\mathrm{total}} = 512$, single-round DAPO $R{=}1, B_{\mathrm{probe}}{=}0$).} \emph{Completed} measures finished reasoning chains; \wpname{}+DAPO outperforms every baseline by up to +10.4~pp while cutting discards up to 8.6~pp (1.28$\times$ updates; hybrid Seed~1 hits \textbf{81.67\%} at 39.8\% discards) and cutting truncation 5.8$\times$.}
\label{tab:cross_family}
\end{table*}

\paragraph{Optimizer Tradeoff and Minority-Class Gains.}
KL-free \wpname{}+DAPO achieves the highest accuracy across all six settings (winning 4/6 vs.\ Uniform DAPO; +0.86~pp $[-0.10,+1.93]$ across 20 unique families, and \textbf{+1.64~pp} $[+0.46,+2.97]$ across all four official-AWS settings), though KL-free updates occasionally drift on Seed~3 biology (66.04\% on 4B; 65.42\% on 8B). KL-regularized Unified GRPO ($\beta{=}0.04$) keeps tight seed SD ($\pm$0.6--2.6~pp) with zero collapses. Unweighted \textbf{Macro-F1} confirms minority-class gains across all six settings (Appendix~\ref{app:macrof1}: AWS 4B 69.9$\to$74.2; AWS 8B 86.2$\to$\textbf{89.5}; \texttt{DeepSeek-R1} 68.0$\to$\textbf{77.2}; Extended CoT 85.6$\to$\textbf{95.0}), and oracle runs on structured domains reach 95.00\% on Bio and 97.69\% on IAM (Appendix~\ref{app:multiseed}).

\subsection{Cross-Family Models, CoT, and Rollout Efficiency}
\label{sec:cross_family}

Table~\ref{tab:cross_family} and Figure~\ref{fig:rlvr_gains}(b,c,e) verify transfer to a Llama-3.1 distilled backbone and extended CoT:
\textbf{Cross-Family \texttt{DeepSeek-R1-Llama-8B}:} \wpname{}+DAPO reaches \textbf{79.79\%} (Macro-F1 \textbf{77.2}; hybrid Seed~1 \textbf{81.67\%}), beating \texttt{GPT-5.1} (\textbf{+8.54~pp} $[+3.33,+14.90]$), \texttt{Claude 4.6} (\textbf{+8.54~pp} $[+4.38,+13.75]$), Random (\textbf{+7.50~pp} $[+3.96,+11.56]$), and Uniform DAPO (\textbf{+4.27~pp}, $p{=}0.027$) at 97.5\% chain completion.
\textbf{Extended CoT \texttt{Qwen3-4B} (1,536 tokens):} From 77.08\% base (20.42\% truncated), \wpname{}+DAPO reaches \textbf{93.33\%} (\textbf{+16.25~pp} $[+6.67,+27.29]$; Macro-F1 \textbf{95.0}), beating \texttt{Claude 4.6} (\textbf{+8.12~pp} $[+2.71,+14.79]$), Random (\textbf{+10.42~pp} $[+4.79,+16.67]$), and Uniform DAPO (\textbf{+3.13~pp}, $p{=}0.024$) while cutting truncation \textbf{5.8$\times$} to \textbf{3.54\%}.
\textbf{Lower DAPO Waste:} Across \textbf{all six settings} (Figure~\ref{fig:rlvr_gains}e), \wpname{} reduces zero-variance discards: by \textbf{8.6~pp} on \texttt{DeepSeek-R1} (1.18$\times$ updates; 12.2~pp hybrid), \textbf{7.8~pp} on AWS 8B (1.17$\times$) and Extended CoT (\textbf{1.28$\times$}), and \textbf{6.0~pp} on AWS 4B (1.16$\times$).

\begin{figure*}[t]
    \centering
    \includegraphics[width=0.64\textwidth]{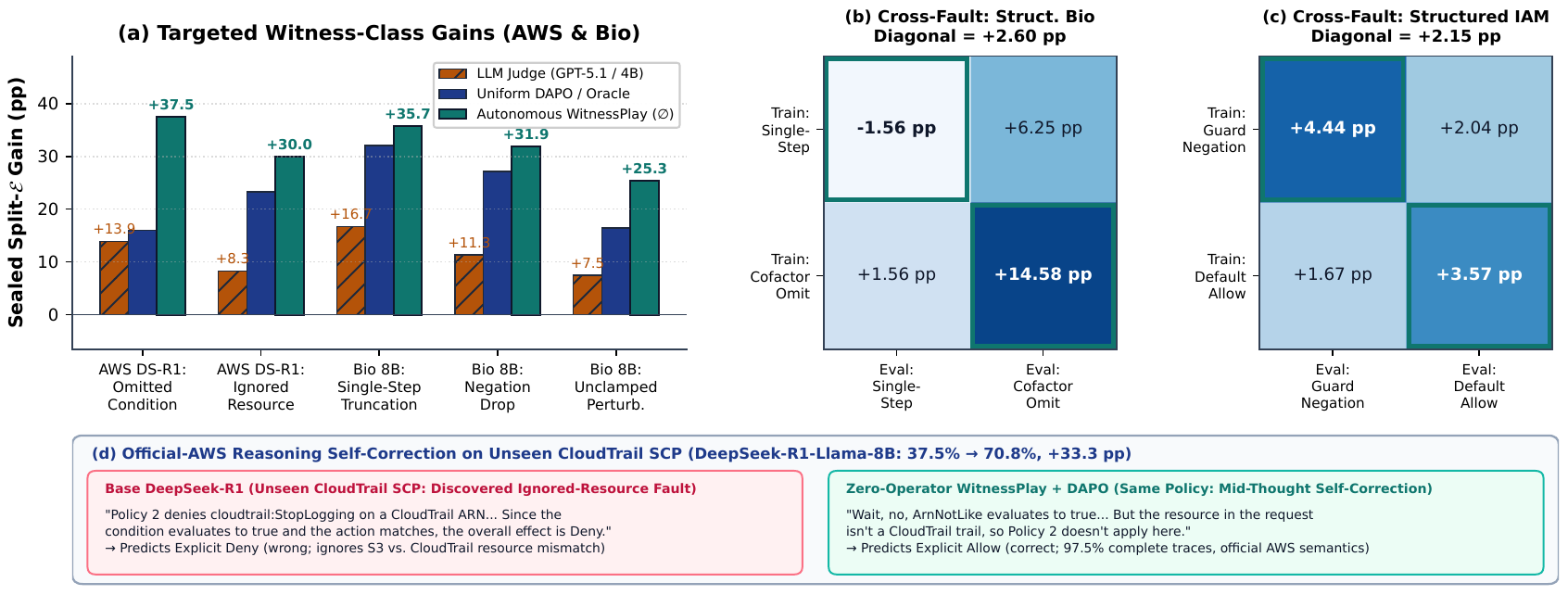}
    \caption{\textbf{Mechanistic evaluation on sealed $\mathcal{E}$.} \textbf{(a)} Cold-start \wpname{} concentrates gains on discovered witness classes, outperforming \texttt{GPT-5.1}, Uniform DAPO, and the oracle on \texttt{DeepSeek-R1} AWS and Bio 8B. \textbf{(b--c)} Positive diagonal cross-fault specificity on Structured Bio (+2.60~pp) and Structured IAM (+2.15~pp). \textbf{(d)} Paired \texttt{DeepSeek-R1} traces showing mid-thought self-correction on an unseen official-AWS CloudTrail policy (+33.3~pp).}
    \label{fig:mechanistic}
\end{figure*}

\subsection{Controlled Isolations: Synthesis, Budget, Rounds, and KL}
\label{sec:ablations}

\begin{table}[t]
\centering
\scriptsize
\setlength{\tabcolsep}{2.7pt}
\renewcommand{\arraystretch}{0.99}
\resizebox{\columnwidth}{!}{%
\begin{tabular}{lcc}
\toprule
\textbf{Controlled Isolation (Sealed $\mathcal{E}$, 2 Seeds)} & \textbf{AWS (R1-8B / 4B)} & \textbf{Bio (4B / 8B)} \\
\midrule
\textbf{(A) Synthesis:} Uniform Real Baseline ($B{=}512$) & 75.52 {\scriptsize(52.0\% discards)} & 74.69 \\
Arm~1: Uniform Synthesis (same pool + quotas) & 76.25 {\scriptsize(45.3\% discards)} & 75.42 \\
Arm~2: Structural Witness (15/26 1-switch, unweighted) & 79.48 {\scriptsize(44.1\% discards)} & 76.98 \\
\textbf{Arm~3: Full \wpname{}} (learned $\hat{\theta}, v$) & \textbf{79.79} {\scriptsize(\textbf{43.4\%} discards)} & \textbf{77.50} \\
\midrule
\textbf{(B) Fresh $B{=}992$:} Uniform DAPO ($512{\to}992$) & 75.52 $\to$ 77.50 & n/a \\
\textbf{\wpname{}+DAPO} ($480$ probe $+ 512$ RL) & \textbf{79.79} {\scriptsize(\textbf{+2.29~pp})} & n/a \\
\midrule
\textbf{(C) Multi-Round:} $R{=}1$ Single ($B_{\mathrm{probe}}{=}0$) & \textbf{75.00} & 77.50 \\
$R{=}2$ Frozen ($\mathcal{C}^{(0)}$, $B_{\mathrm{probe}}{=}0$) / $R{=}2$ Adaptive (60) & 74.58 / 73.54 & \textbf{80.00} / 76.56 \\
\midrule
\textbf{(D) KL (Bio 8B):} $\beta{=}0 \to 0.02 \to 0.02{+}$Cosine & n/a & \textbf{83.5} $\to$ 74.2 $\to$ 64.1 \\
\bottomrule
\end{tabular}%
}
\caption{\textbf{Controlled isolations on sealed $\mathcal{E}$ (\%, full seeds in Appendix~\ref{app:per_seed}).} \textbf{(A)}~Witness targeting (+2.40~pp) and learned priorities (+0.41~pp; pooled +2.81~pp $[+0.31,+5.78]$ vs.\ Uniform Synthesis). \textbf{(B)}~Fresh-job 992-rollout test. \textbf{(C)}~Multi-round probe-cost tradeoff. \textbf{(D)}~Isolated KL penalty ($\beta{=}0.02$) vs.\ cosine decay.}
\label{tab:ablations}
\end{table}

Table~\ref{tab:ablations} and Figure~\ref{fig:rlvr_gains}(f) answer \textbf{Q3} (per-seed records in Appendix~\ref{app:per_seed}):
\textbf{(1)~Synthesis (A):} Matching candidate pools (849 AWS / 960 Bio), label quotas (0.90), real/synthetic mix, budget ($B{=}512$), and seeds, \emph{Uniform Synthesis} adds only +0.73~pp on both domains; unweighted single-switch \emph{Structural Witnesses} add +3.23 / +1.56~pp, and \emph{Full \wpname{}} (learned $\hat{\theta}, v$) ranks \#1 on both (pooled 20-family \textbf{+2.81~pp} $[+0.31,+5.78]$, $p{=}0.013$ vs.\ Uniform Synthesis; 43.4\% discards; removing synthesis drops Bio 4B by 7.92~pp).
\textbf{(2)~Fresh $B{=}992$ (B):} Giving Uniform DAPO all 992 rollouts on \texttt{DeepSeek-R1} AWS reaches 77.50\% (55.2\% discards), trailing \wpname{}+DAPO (\textbf{79.79\%}, +2.29~pp).
\textbf{(3)~Multi-Round Tradeoff (C):} Mid-training re-probing finds compound faults (Omitted Condition+NotAction on AWS 4B; Single-Step+OR-to-AND on Bio 4B), yet spending 60 rollouts at $B{=}512$ trails keeping all 512 RL rollouts ($R{=}2$ Frozen \textbf{80.00\%} vs.\ Adaptive 76.56\%, +3.44~pp $[+0.31,+7.19]$).
\textbf{(4)~KL vs.\ Cosine Decay (D):} On Bio 8B DAPO (Seeds 1--2, 83.54\% KL-free), isolated KL ($\beta{=}0.02$, constant learning rate) drops \textbf{$-$9.37~pp} (74.17\%), and adding cosine decay drops another \textbf{$-$10.10~pp} (64.07\%).

\subsection{Mechanistic Evidence and Trace Self-Correction}
\label{sec:mechanistic}

Figure~\ref{fig:mechanistic} answers \textbf{Q4} via Section~\ref{sec:mech_method}'s three diagnostics. On sealed official AWS (\texttt{DeepSeek-R1}, 2 seeds), the top two witness-class gains match \mutsynth{}'s exact two axes: Omitted Condition jumps \textbf{+37.5~pp} (31.9\%$\to$69.4\%, vs.\ +13.9~pp for \texttt{GPT-5.1}) and Ignored Resource jumps \textbf{+30.0~pp} (40.0\%$\to$70.0\%, vs.\ +8.3~pp). On Bio 8B (3-round), cold-start \wpname{} matches or beats the oracle on all 6 witness classes (winning 5/6, tying Synchronous Mixup at +10.7~pp; led by +35.7~pp on Single-Step and +31.9~pp on Negation Drop; Appendix~\ref{app:per_fault}). Cross-fault matrices confirm positive diagonal specificity $\Delta_{\mathrm{diag}}$ on Structured Bio (\textbf{+2.60~pp}) and Structured IAM (\textbf{+2.15~pp}). On an unseen CloudTrail policy (Figure~\ref{fig:mechanistic}d; 37.5\%$\to$\textbf{70.8\%}, +33.3~pp), \wpname{}+DAPO self-corrects mid-trace (\emph{``Wait, no, ArnNotLike evaluates to true... But the resource isn't a CloudTrail trail, so Policy~2 doesn't apply''}).

\section{Related Work}
\label{sec:related}

\paragraph{RLVR and Self-Play.}
Outcome-verified RL drives open reasoning \citep{zelikman-etal-2022-star,shao-etal-2024-deepseekmath,deepseek-ai-2025-r1}, while analyses study exploration limits \citep{yue-etal-2025-rlvr}, zero-variance waste \citep{yu-etal-2025-dapo,liu-etal-2025-drgrpo}, and shortcuts \citep{shao-etal-2026-spurious,yan-etal-2026-spurious-paradox}. Self-play methods \citep{chen-etal-2024-spin,zhao-etal-2025-absolutezero,liu-etal-2025-spiral,huang-etal-2025-rzero,nok-barone-2026-improving} co-evolve tasks and solvers; \wpname{} turns parameterized verifiers into counterfactual task generators for unseen specifications.

\paragraph{Judges, Bug Models, and Mutation Testing.}
Verbal judges \citep{zheng-etal-2023-judging} guide DiagEvo \citep{wei-etal-2026-diagevo}, counterfactual self-evolution \citep{han-etal-2026-counterfactual}, invariance tests \citep{demir-etal-2026-counterfactual}, and CollabLLM \citep{wu-etal-2025-collabllm}, building on procedural bug models \citep{brown-burton-1978-diagnostic,liu-etal-2017-iterative}. Mutation testing \citep{demillo-etal-1978-hints,jia-harman-2011-mutation} informs LLM test generation \citep{wang-etal-2026-mutation,sun-etal-2026-swe,xu-etal-2026-two}, program-of-thoughts \citep{chen-etal-2023-pot}, and rule benchmarks \citep{dou-etal-2026-deonticbench}; \wpname{} inverts it to discover errors and synthesize training witnesses.

\section{Conclusion}
\label{sec:conclusion}

Scaling RLVR requires curricula tuned to each model's blind spots rather than static datasets or brittle verbal judges. \textbf{Autonomous \wpname{}} shows that a parameterized verifier alone suffices to discover single- and compound errors, synthesize balanced unseen witnesses, and improve post-training accuracy and efficiency.

% ============================================================================
% MANDATORY LIMITATIONS & ETHICS (Uncounted after Conclusion per ACL 2027 CFP)
% ============================================================================
\clearpage
\section*{Limitations}

We highlight four constructive boundaries of Autonomous \wpname{}:

\begin{enumerate}[leftmargin=1.4em,itemsep=2pt,topsep=2pt]
    \item \textbf{Diagnostic Startup Cost and Amortization.} While all diagnostic curricula share one cached 480-rollout pre-training probe on $\mathcal{D}$, a single fresh \wpname{} job without an existing cache consumes $480 + 512 = 992$ end-to-end solver generations versus $512$ for Uniform DAPO (amortized to $+31.3\%$ across 3 jobs sharing the cache). Our main sample-efficiency claims therefore apply to training-phase rollouts conditional on a diagnostic cache, although our fresh-job $B{=}992$ comparison (Section~\ref{sec:ablations}) shows \wpname{}+DAPO still outperforms Uniform DAPO even when Uniform DAPO receives all 992 rollouts.
    \item \textbf{Parameterized Verifier Scope and Fault Identifiability.} Although \wpname{} requires zero hand-written bug catalogs ($\mathcal{C}^{(0)}{=}\emptyset$), it assumes a deterministic verifier exposing searchable semantic switches $\mathcal{K}$. Moreover, matching wrong outputs to an executable mutant identifies predictive behavioral equivalence within $\mathcal{K}$ rather than uniquely proving the model's internal neural computation; automating switch extraction via abstract syntax tree (AST) program mutation remains future work.
    \item \textbf{Adaptive Statistical Testing and Short-Horizon Multi-Round Tradeoffs.} Gate~G3's exact Poisson-binomial test assumes task-level conditional independence while staged search is adaptive; although our 400-replicate family-block permutation and correlated-family (intra-class correlation $0.33$) null audits confirm an empirical family-wise error rate of 0.75\% (Appendix~\ref{app:math}), formal post-selection guarantees remain open. Likewise, our matched multi-round isolation shows that while mid-training re-probing unmasks genuine compound faults, deducting $B_{\mathrm{probe}}{=}60$ rollouts at $B_{\mathrm{total}}{=}512$ is net-negative relative to frozen two-round escalation; adaptive re-probing is therefore best suited to longer training horizons ($B_{\mathrm{RL}} \gg B_{\mathrm{probe}}$).
    \item \textbf{Optimizer Variance, Discrete Outcomes, and Scale.} KL-free \wpname{}+DAPO achieves the highest 6-setting accuracy and lowest rollout waste while KL-regularized GRPO ($\beta{=}0.04$) eliminates seed-3 biology variance, as both isolated KL ($\beta{=}0.02$) and cosine learning-rate decay degrade short-horizon DAPO. Scaling beyond 3--8 discrete classes and 8B models to continuous verifiers, multi-turn agents, and larger backbones ($\ge$32B) is a natural next step.
\end{enumerate}

\section*{Ethical Considerations}

All real-world datasets evaluated in this work are public, non-personal, and open-source. Production AWS Organizations SCP templates and AWS Managed IAM policies contain no proprietary credentials or personally identifiable information, and CellCollective and Biodivine Boolean networks \citep{helikar-etal-2012-cellcollective,pastva-etal-2023-bbm} are peer-reviewed scientific models. Improving verifiable cloud access-control auditing supports defensive security engineering and misconfiguration prevention, and every experiment runs strictly offline without contacting live cloud infrastructure.

% ============================================================================
% REFERENCES
% ============================================================================
\bibliography{custom}

@article{dempster-etal-1977-em,
  title={Maximum Likelihood from Incomplete Data via the {EM} Algorithm},
  author={Dempster, Arthur P. and Laird, Nan M. and Rubin, Donald B.},
  journal={Journal of the Royal Statistical Society: Series B (Methodological)},
  volume={39},
  number={1},
  pages={1--22},
  year={1977},
  doi={10.1111/j.2517-6161.1977.tb01600.x}
}

@article{brown-burton-1978-diagnostic,
  title={Diagnostic Models for Procedural Bugs in Basic Mathematical Skills},
  author={Brown, John Seely and Burton, Richard R.},
  journal={Cognitive Science},
  volume={2},
  number={2},
  pages={155--192},
  year={1978},
  doi={10.1207/s15516709cog0202_4}
}

@article{demillo-etal-1978-hints,
  title={Hints on Test Data Selection: Help for the Practicing Programmer},
  author={DeMillo, Richard A. and Lipton, Richard J. and Sayward, Frederick G.},
  journal={Computer},
  volume={11},
  number={4},
  pages={34--41},
  year={1978},
  doi={10.1109/C-M.1978.218136}
}

@book{efron-tibshirani-1994-bootstrap,
  title={An Introduction to the Bootstrap},
  author={Efron, Bradley and Tibshirani, Robert J.},
  year={1994},
  publisher={Chapman and Hall/CRC},
  doi={10.1201/9780429246593}
}

@article{jia-harman-2011-mutation,
  title={An Analysis and Survey of the Development of Mutation Testing},
  author={Jia, Yue and Harman, Mark},
  journal={IEEE Transactions on Software Engineering},
  volume={37},
  number={5},
  pages={649--678},
  year={2011},
  doi={10.1109/TSE.2010.62}
}

@article{helikar-etal-2012-cellcollective,
  title={The Cell Collective: Toward an Open and Collaborative Approach to Systems Biology},
  author={Helikar, Tom{\'a}{\v{s}} and Kowal, Bryan and McClenathan, Sean and Bruckner, Mitchell and Rowley, Tristan and Madrahimov, Alex and Wicks, Ben and Shrestha, Manish and Limbu, Kahani and Rogers, Jim A.},
  journal={BMC Systems Biology},
  volume={6},
  number={1},
  pages={96},
  year={2012},
  doi={10.1186/1752-0509-6-96}
}

@inproceedings{liu-etal-2017-iterative,
  title={Iterative Machine Teaching},
  author={Liu, Weiyang and Dai, Bo and Humayun, Ahmad and Tay, Charlene and Yu, Chen and Smith, Linda B. and Rehg, James M. and Song, Le},
  booktitle={Proceedings of the 34th International Conference on Machine Learning},
  pages={2149--2158},
  year={2017},
  volume={70},
  series={Proceedings of Machine Learning Research},
  publisher={PMLR},
  url={https://proceedings.mlr.press/v70/liu17b.html}
}

@inproceedings{hu-etal-2022-lora,
  title={{LoRA}: Low-Rank Adaptation of Large Language Models},
  author={Hu, Edward J. and Shen, Yelong and Wallis, Phillip and Allen-Zhu, Zeyuan and Li, Yuanzhi and Wang, Shean and Wang, Lu and Chen, Weizhu},
  booktitle={International Conference on Learning Representations},
  year={2022},
  url={https://arxiv.org/abs/2106.09685}
}

@inproceedings{zelikman-etal-2022-star,
  title={{STaR}: Bootstrapping Reasoning With Reasoning},
  author={Zelikman, Eric and Wu, Yuhuai and Mu, Jesse and Goodman, Noah},
  booktitle={Advances in Neural Information Processing Systems},
  year={2022},
  url={https://arxiv.org/abs/2203.14465}
}

@article{chen-etal-2023-pot,
  title={Program of Thoughts Prompting: Disentangling Computation from Reasoning for Numerical Reasoning Tasks},
  author={Chen, Wenhu and Ma, Xueguang and Wang, Xinyi and Cohen, William W.},
  journal={Transactions on Machine Learning Research},
  year={2023},
  url={https://arxiv.org/abs/2211.12588}
}

@article{pastva-etal-2023-bbm,
  title={Repository of Logically Consistent Real-World Boolean Network Models},
  author={Pastva, Samuel and {\v{S}}afr{\'a}nek, David and Bene{\v{s}}, Nikola and Brim, Lubo{\v{s}} and Henzinger, Thomas A.},
  journal={bioRxiv},
  year={2023},
  doi={10.1101/2023.06.12.544361}
}

@inproceedings{zheng-etal-2023-judging,
  title={Judging {LLM}-as-a-Judge with {MT}-Bench and Chatbot Arena},
  author={Zheng, Lianmin and Chiang, Wei-Lin and Sheng, Ying and Zhuang, Siyuan and Wu, Zhanghao and Zhuang, Yonghao and Lin, Zi and Li, Zhuohan and Li, Dacheng and Xing, Eric P. and Zhang, Hao and Gonzalez, Joseph E. and Stoica, Ion},
  booktitle={Advances in Neural Information Processing Systems},
  volume={36},
  year={2023},
  url={https://arxiv.org/abs/2306.05685}
}

@article{grattafiori-etal-2024-llama3,
  title={The {Llama} 3 Herd of Models},
  author={Grattafiori, Aaron and Dubey, Abhimanyu and Jauhri, Abhinav and Pandey, Abhinav and Kadian, Abhishek and Al-Dahle, Ahmad and Letman, Aiesha and Mathur, Akhil and Schelten, Alan and Vaughan, Alex and others},
  journal={arXiv preprint arXiv:2407.21783},
  year={2024},
  url={https://arxiv.org/abs/2407.21783}
}

@inproceedings{chen-etal-2024-spin,
  title={Self-Play Fine-Tuning Converts Weak Language Models to Strong Language Models},
  author={Chen, Zixiang and Deng, Yihe and Yuan, Huizhuo and Ji, Kaixuan and Gu, Quanquan},
  booktitle={Proceedings of the 41st International Conference on Machine Learning},
  year={2024},
  url={https://arxiv.org/abs/2401.01335}
}

@article{shao-etal-2024-deepseekmath,
  title={{DeepSeekMath}: Pushing the Limits of Mathematical Reasoning in Open Language Models},
  author={Shao, Zhihong and Wang, Peiyi and Zhu, Qihao and Xu, Runxin and Song, Junxiao and Bi, Xiao and Zhang, Haowei and Zhang, Mingchuan and Li, Y. K. and Wu, Y. and Guo, Daya},
  journal={arXiv preprint arXiv:2402.03300},
  year={2024},
  url={https://arxiv.org/abs/2402.03300}
}

@article{deepseek-ai-2025-r1,
  title={{DeepSeek-R1}: Incentivizing Reasoning Capability in {LLM}s via Reinforcement Learning},
  author={{DeepSeek-AI} and Guo, Daya and Yang, Dejian and Zhang, Haowei and Song, Junxiao and Zhang, Ruoyu and Xu, Runxin and Zhu, Qihao and Ma, Shirong and Wang, Peiyi and others},
  journal={arXiv preprint arXiv:2501.12948},
  year={2025},
  url={https://arxiv.org/abs/2501.12948}
}

@inproceedings{wu-etal-2025-collabllm,
  title={{CollabLLM}: From Passive Responders to Active Collaborators},
  author={Wu, Shirley and Galley, Michel and Peng, Baolin and Cheng, Hao and Li, Gavin and Dou, Yao and Cai, Weixin and Zou, James and Leskovec, Jure and Gao, Jianfeng},
  booktitle={Proceedings of the 42nd International Conference on Machine Learning},
  volume={267},
  series={Proceedings of Machine Learning Research},
  year={2025},
  publisher={PMLR},
  url={https://arxiv.org/abs/2502.00640}
}

@article{yu-etal-2025-dapo,
  title={{DAPO}: An Open-Source {LLM} Reinforcement Learning System at Scale},
  author={Yu, Qiying and Zhang, Zheng and Zhu, Ruofei and Yuan, Yufeng and Zuo, Xiaochen and Yue, Yu and Dai, Weinan and Fan, Tiantian and Liu, Gaohong and Liu, Lingjun and others},
  journal={arXiv preprint arXiv:2503.14476},
  year={2025},
  url={https://arxiv.org/abs/2503.14476}
}

@article{liu-etal-2025-drgrpo,
  title={Understanding {R1-Zero}-Like Training: A Critical Perspective},
  author={Liu, Zichen and Chen, Changyu and Li, Wenjun and Qi, Penghui and Pang, Tianyu and Du, Chao and Lee, Wee Sun and Lin, Min},
  journal={arXiv preprint arXiv:2503.20783},
  year={2025},
  url={https://arxiv.org/abs/2503.20783}
}

@inproceedings{yue-etal-2025-rlvr,
  title={Does Reinforcement Learning Really Incentivize Reasoning Capacity in {LLM}s Beyond the Base Model?},
  author={Yue, Yang and Chen, Zhiqi and Lu, Rui and Zhao, Andrew and Wang, Zhaokai and Yue, Yang and Song, Shiji and Huang, Gao},
  booktitle={Advances in Neural Information Processing Systems},
  year={2025},
  url={https://arxiv.org/abs/2504.13837}
}

@inproceedings{zhao-etal-2025-absolutezero,
  title={Absolute Zero: Reinforced Self-Play Reasoning with Zero Data},
  author={Zhao, Andrew and Wu, Yiran and Yue, Yang and Wu, Tong and Xu, Quentin and Yue, Yang and Lin, Matthieu and Wang, Shenzhi and Wu, Qingyun and Zheng, Zilong and Huang, Gao},
  booktitle={Advances in Neural Information Processing Systems},
  year={2025},
  url={https://arxiv.org/abs/2505.03335}
}

@article{yang-etal-2025-qwen3,
  title={Qwen3 Technical Report},
  author={Yang, An and Li, Anfeng and Yang, Baosong and Zhang, Beichen and Hui, Binyuan and Zheng, Bo and Yu, Bowen and Gao, Chang and Huang, Chengen and Lv, Chenxu and others},
  journal={arXiv preprint arXiv:2505.09388},
  year={2025},
  url={https://arxiv.org/abs/2505.09388}
}

@article{liu-etal-2025-spiral,
  title={{SPIRAL}: Self-Play on Zero-Sum Games Incentivizes Reasoning via Multi-Agent Multi-Turn Reinforcement Learning},
  author={Liu, Bo and Guertler, Leon and Yu, Simon and Liu, Zichen and Qi, Penghui and Balcells, Daniel and Liu, Mickel and Tan, Cheston and Shi, Weiyan and Lin, Min and Lee, Wee Sun and Jaques, Natasha},
  journal={arXiv preprint arXiv:2506.24119},
  year={2025},
  url={https://arxiv.org/abs/2506.24119}
}

@article{huang-etal-2025-rzero,
  title={{R-Zero}: Self-Evolving Reasoning {LLM} from Zero Data},
  author={Huang, Chengsong and Yu, Wenhao and Wang, Xiaoyang and Zhang, Hongming and Li, Zongxia and Li, Ruosen and Huang, Jiaxin and Mi, Haitao and Yu, Dong},
  journal={arXiv preprint arXiv:2508.05004},
  year={2025},
  url={https://arxiv.org/abs/2508.05004}
}

@article{dou-etal-2026-deonticbench,
  title={{DeonticBench}: A Benchmark for Reasoning over Rules},
  author={Dou, Guangyao and Brena, Luis and Deo, Akhil and others},
  journal={arXiv preprint arXiv:2604.04443},
  year={2026},
  url={https://arxiv.org/abs/2604.04443}
}

@inproceedings{shao-etal-2026-spurious,
  title={Spurious Rewards: Rethinking Training Signals in {RLVR}},
  author={Shao, Rulin and Li, Shuyue Stella and Xin, Rui and Geng, Scott and Wang, Yiping and Oh, Sewoong and Du, Simon Shaolei and Lambert, Nathan and Min, Sewon and Krishna, Ranjay and Tsvetkov, Yulia and Hajishirzi, Hannaneh and Koh, Pang Wei and Zettlemoyer, Luke},
  booktitle={Proceedings of the 43rd International Conference on Machine Learning},
  pages={110167--110207},
  year={2026},
  volume={306},
  series={Proceedings of Machine Learning Research},
  publisher={PMLR},
  url={https://proceedings.mlr.press/v306/shao26d.html}
}

@inproceedings{yan-etal-2026-spurious-paradox,
  title={Spurious Rewards Paradox: Mechanistically Understanding How {RLVR} Activates Memorization Shortcuts in {LLM}s},
  author={Yan, Lecheng and Li, Ruizhe and Chen, Guanhua and Li, Qing and Geng, Jiahui and Li, Wenxi and Wang, Longyue and Lyu, Chenyang},
  booktitle={Proceedings of the 43rd International Conference on Machine Learning},
  pages={143694--143725},
  year={2026},
  volume={306},
  series={Proceedings of Machine Learning Research},
  publisher={PMLR},
  url={https://proceedings.mlr.press/v306/yan26f.html}
}

@inproceedings{nok-barone-2026-improving,
  title={Improving {LLM} Code Reasoning via Semantic Equivalence Self-Play with Formal Verification},
  author={Nok, Poon Tsz and Barone, Antonio Valerio Miceli},
  booktitle={Findings of the Association for Computational Linguistics: ACL 2026},
  pages={32273--32292},
  year={2026},
  address={San Diego, California, United States},
  publisher={Association for Computational Linguistics},
  url={https://aclanthology.org/2026.findings-acl.1615/},
  doi={10.18653/v1/2026.findings-acl.1615}
}

@inproceedings{sun-etal-2026-swe,
  title={{SWE}-Mutation: Can {LLM}s Generate Reliable Test Suites in Software Engineering?},
  author={Sun, Yuxuan and Zhao, Yuze and Wang, Yufeng and Du, Yao and Ma, Zhiyuan and Wang, Jinbo and Zhang, Mengdi and Zhang, Kai and Huang, Zhenya},
  booktitle={Findings of the Association for Computational Linguistics: ACL 2026},
  pages={39651--39674},
  year={2026},
  address={San Diego, California, United States},
  publisher={Association for Computational Linguistics},
  url={https://aclanthology.org/2026.findings-acl.1976/},
  doi={10.18653/v1/2026.findings-acl.1976}
}

@article{wang-etal-2026-mutation,
  title={Mutation-Guided Unit Test Generation With a Large Language Model},
  author={Wang, Guancheng and Xu, Qinghua and Briand, Lionel and Liu, Kui},
  journal={IEEE Transactions on Software Engineering},
  volume={52},
  number={5},
  year={2026},
  doi={10.1109/TSE.2026.3682975}
}

@inproceedings{xu-etal-2026-two,
  title={Two-Stage Reinforcement Learning for Sound and Adversarial Test Generation in Code {LLM}s},
  author={Xu, Jiacheng and Zhang, Wentao and Lyu, Zhiyi and Zhang, Fuxiang and Wang, Chaojie and Liu, Yang and An, Bo},
  booktitle={Findings of the Association for Computational Linguistics: EMNLP 2026},
  pages={37031--37051},
  year={2026},
  address={Budapest, Hungary},
  publisher={Association for Computational Linguistics},
  url={https://aclanthology.org/2026.findings-emnlp.1732/},
  doi={10.18653/2026.findings-emnlp.1732}
}

@article{wei-etal-2026-diagevo,
  title={Learning What to Practice: Diagnosis-Guided Self-Evolution for Language Models},
  author={Wei, Xincheng and Ding, Yifan and Xiong, Fucheng and others},
  journal={arXiv preprint arXiv:2609.00768},
  year={2026},
  url={https://arxiv.org/abs/2609.00768}
}

@article{han-etal-2026-counterfactual,
  title={Counterfactual Self-Evolving Agents for Evidence-Grounded Reasoning},
  author={Han, Xing and Wang, Yuxin and Chen, Chen and others},
  journal={arXiv preprint arXiv:2609.32870},
  year={2026},
  url={https://arxiv.org/abs/2609.32870}
}

@article{demir-etal-2026-counterfactual,
  title={Aligning Language Models Towards Counterfactual Invariance},
  author={Demir, Basar and Shen, Emily and Vepuri, Ksheeraj Sai and others},
  journal={arXiv preprint arXiv:2610.22942},
  year={2026},
  url={https://arxiv.org/abs/2610.22942}
}

@article{peirce-1884-numerical,
  title={The Numerical Measure of the Success of Predictions},
  author={Peirce, Charles Sanders},
  journal={Science},
  volume={ns-4},
  number={93},
  pages={453--454},
  year={1884}
}

@article{benjamini-hochberg-1995-fdr,
  title={Controlling the False Discovery Rate: A Practical and Powerful Approach to Multiple Testing},
  author={Benjamini, Yoav and Hochberg, Yosef},
  journal={Journal of the Royal Statistical Society: Series B (Methodological)},
  volume={57},
  number={1},
  pages={289--300},
  year={1995}
}

% ============================================================================
% APPENDICES (Uncounted)
% ============================================================================
\clearpage
\appendix

\section{Dataset Provenance and Prior-Art Comparison}
\label{app:provenance}

\paragraph{Public Provenance and Exact Dataset Sizes.}
Every domain partitions 30 strictly disjoint specification families evenly into $\mathcal{D}/\mathcal{T}/\mathcal{E}$ (10/10/10 families), totaling \textbf{5,460 tasks across 150 disjoint families} (1,820 tasks per split):
\begin{itemize}[leftmargin=1.2em,itemsep=1pt,topsep=2pt]
    \item \textbf{Production AWS Policies (240/240/240 = 720 tasks):} 15 verbatim AWS Organizations Service Control Policy (SCP) guardrails from \texttt{aws-samples/\allowbreak service-control-policy-examples} and 15 AWS Managed IAM policies from \texttt{SummitRoute/\allowbreak aws\_managed\_policies}, evaluated under official AWS precedence (\texttt{Explicit Deny} $>$ \texttt{Explicit Allow} $>$ \texttt{Implicit Deny}).
    \item \textbf{Published Biological Networks (240/240/240 = 720 tasks):} 30 deduplicated peer-reviewed Boolean gene regulatory networks from CellCollective and Biodivine Boolean Models (\texttt{sybila/\allowbreak biodivine-boolean-models}; \citealp{helikar-etal-2012-cellcollective,pastva-etal-2023-bbm}), extracting interacting 3-gene signaling cascades with verbatim \texttt{.bnet} Boolean rules under 2-step synchronous updates and persistent gene knockouts (forced OFF) or activations (forced ON).
    \item \textbf{Controlled Synthetic Domains:} Structured Bio (\textbf{300/300/300 = 900 tasks}), Structured IAM (\textbf{400/400/400 = 1,200 tasks}), and Policy Selection (\textbf{640/640/640 = 1,920 tasks}).
\end{itemize}

\paragraph{Relationship to Prior Art.}
Table~\ref{tab:app_prior_art} maps each methodological component and baseline to its prior-art lineage and the exact experimental hypothesis it isolates under our matched training-phase equal-budget protocol ($B_{\mathrm{total}}$ in Section~\ref{sec:problem}).

\begin{table*}[t]
\centering
\footnotesize
\setlength{\tabcolsep}{4.5pt}
\renewcommand{\arraystretch}{1.14}
\begin{tabular}{lp{5.0cm}p{5.8cm}}
\toprule
\textbf{Method / Component} & \textbf{Prior-Art Lineage \& Borrowed Idea} & \textbf{Experimental Hypothesis Isolated} \\
\midrule
Uniform Random GRPO & Outcome-only RLVR \citep{shao-etal-2024-deepseekmath} & Standard GRPO without diagnostic task selection \\
Uniform DAPO & Asymmetric clipping + Dynamic Sampling \citep{yu-etal-2025-dapo} & Whether online zero-variance filtering alone fixes rollout waste \\
Target-Screened & Online difficulty screening on $\mathcal{T}$ & Whether zero-shot $\mathcal{D}\to\mathcal{T}$ transfer beats spending $B_{\mathrm{total}}/2$ screening $\mathcal{T}$ \\
Three-Judge \texttt{DiagEvo} & Verbal LLM-judge curricula \citep{zheng-etal-2023-judging,wei-etal-2026-diagevo} & Whether open (\texttt{Qwen3-4B}) or frontier (\texttt{GPT-5.1}, \texttt{Claude 4.6}) prose diagnosis matches executable discovery \\
Hand-Written Oracle & Procedural bug modeling \& mutation testing \citep{brown-burton-1978-diagnostic,demillo-etal-1978-hints} & Prior-knowledge upper bound (8--9 human-authored mutants) vs.\ cold-start ($\mathcal{C}^{(0)} = \emptyset$) \\
\midrule
\textbf{\mutsynth{} (Ours)} & Inverted mutation testing + Peirce skill + BH false-discovery control + staged search \citep{peirce-1884-numerical,benjamini-hochberg-1995-fdr} & Statistically gated single- and two-switch fault discovery directly from verifier switches (zero prose judges) \\
\textbf{\slipcfm{} + Synthesis} & Closed-form Expectation--Maximization + greedy diminishing-returns diversity \citep{dempster-etal-1977-em} & Zero-shot fault-odds transfer to unseen $\mathcal{T}$ with label quotas and coverage-gated hybrid mixing \\
\bottomrule
\end{tabular}
\caption{\textbf{Prior-art lineage and hypothesis mapping across baselines and \wpname{} components.} All methods share identical base models, LoRA settings, fail-closed verifiers, disjoint family splits ($\mathcal{D}\perp\mathcal{T}\perp\mathcal{E}$), and training-phase budget $B_{\mathrm{total}}$.}
\label{tab:app_prior_art}
\end{table*}

\section{Complete 8-Setting Verbal Judge Attribution Audit}
\label{app:frontier}

Table~\ref{tab:app_frontier_8} reports exact attribution agreement and unseen-family ($\mathcal{D}\to\mathcal{T}$) predictive NLL across all eight audited benchmark and model settings (two synthetic schemas, Policy Selection and Structured IAM, plus all six real-world settings; Structured Bio was not separately audited with frontier LLM judges) for \texttt{Qwen3-4B}, \texttt{GPT-5.1}, and \texttt{Claude Sonnet 4.6}. All 1,784 frontier judge queries (plus open \texttt{Qwen3-4B} audits) completed without API or parsing errors. We compare verbal judges directly against executable fault models and Empirical Error Frequency (EEF, which predicts a constant domain error rate fitted on $\mathcal{D}$).

\begin{table*}[t]
\centering
\small
\resizebox{\textwidth}{!}{%
\begin{tabular}{lccccccc}
\toprule
\textbf{Domain (Model / Mode)} & \textbf{Qwen3-4B Agree} & \textbf{GPT-5.1 Agree} & \textbf{Claude 4.6 Agree} & \textbf{GPT-5.1 NLL} & \textbf{Claude 4.6 NLL} & \textbf{Auto / CFM NLL} & \textbf{EEF NLL} \\
\midrule
Policy Selection (4B) & 72.5\% & \textbf{94.4\%} & \textbf{93.1\%} & 0.417 & 0.413 & \textbf{0.402} (CFM) & 0.878 \\
Structured IAM (4B) & 77.4\% & 48.4\% & \textbf{80.6\%} & 0.598 & 0.585 & \textbf{0.406} (CFM) & 0.513 \\
\midrule
Production AWS (4B) & 19.4\% & 33.1\% & 39.4\% & 0.842 & 0.749 & \textbf{0.708} (Auto) / 0.706 (Oracle) & 0.845 \\
Production AWS (8B) & 25.6\% & 35.9\% & 48.7\% & 1.062 & 0.865 & \textbf{0.794} (Auto) / 0.814 (Oracle) & 0.841 \\
Published Bio (4B) & 19.9\% & 27.5\% & 25.0\% & 1.250 & 1.731 & \textbf{1.298} (Auto) / 1.274 (Oracle) & 1.374 \\
Published Bio (8B) & 25.2\% & 16.1\% & 23.8\% & 1.427 & 1.478 & \textbf{1.442} (Auto) / 1.378 (Oracle) & 1.471 \\
\midrule
AWS \texttt{DeepSeek-R1-Llama-8B} (CoT) & n/a & 51.5\% & 56.7\% & 1.131 & 1.097 & \textbf{1.025} (Auto) / 1.042 (Oracle) & 1.171 \\
AWS \texttt{Qwen3-4B} (Extended CoT) & n/a & 34.6\% & 50.0\% & 0.832 & 0.827 & \textbf{0.670} (Auto) / 0.644 (Oracle) & 0.681 \\
\bottomrule
\end{tabular}%
}
\caption{\textbf{Complete 8-setting verbal LLM judge versus executable counterfactual attribution audit ($\mathcal{D}\to\mathcal{T}$).} Frontier judges achieve 93\%--94\% exact agreement on clean synthetic schemas yet drop to 16\%--28\% on published biological networks and 33\%--57\% on official production AWS policies even when provided full CoT reasoning traces.}
\label{tab:app_frontier_8}
\end{table*}

\paragraph{Qualitative Frontier Judge Failure Modes.}
On Published Bio (8B) diagnostic failures ($n{=}143$), \texttt{GPT-5.1} assigns the catch-all ``Residual Other'' class to \textbf{52/143 (36.4\%)} failures and \texttt{Claude 4.6} assigns it to \textbf{49/143 (34.3\%)}. Three audited examples illustrate this systematic failure:
\begin{itemize}[leftmargin=1.2em,itemsep=1pt,topsep=2pt]
    \item \textbf{CellCollective Pathway Model~17:} Five exact biological mutants match the solver's wrong final state, yet \texttt{GPT-5.1} outputs ``Residual Other.''
    \item \textbf{CellCollective Pathway Model~24:} Unique deterministic witness Negation Drop explains the failure exactly, yet \texttt{Claude 4.6} outputs ``Residual Other.''
    \item \textbf{Official AWS Policy~08 (\texttt{AWS08.q016}, 4B) \& Policy~12 (\texttt{AWS12.q010}, 8B):} Unique deterministic witness Exact-Only Wildcard explains both failures, yet on \texttt{AWS08.q016} \texttt{GPT-5.1} predicts Implicit-as-Explicit and \texttt{Claude 4.6} predicts ``Residual Other,'' while on \texttt{AWS12.q010} both frontier judges predict Condition Omitted.
\end{itemize}
Because assigning failures to ``Residual Other'' inflates uniform residual error mass, \texttt{GPT-5.1}'s aggregate biology NLL can appear numerically near EEF while its downstream fault-guided curriculum trails \wpname{} (Table~\ref{tab:master_auto}).

\section{Complete Per-Seed Real-World RLVR and Controlled Isolation Records}
\label{app:per_seed}

Table~\ref{tab:app_per_seed} reports every individual seed accuracy across the four direct real-world benchmarks, and Table~\ref{tab:app_review_ablations} reports all 18 additional policies from our controlled isolation studies.

\begin{table*}[t]
\centering
\small
\resizebox{\textwidth}{!}{%
\begin{tabular}{llccccc}
\toprule
\textbf{Benchmark} & \textbf{Method} & \textbf{Seeds} & \textbf{Per-Seed Acc (\%)} & \textbf{Mean $\pm$ SD} & \textbf{95\% CI vs.\ Base} & \textbf{Truncated} \\
\midrule
\multirow{6}{*}{\shortstack[l]{\textbf{Production AWS}\\\textbf{(4B, Base 70.21\%)}}}
& \texttt{DiagEvo}-Style (\texttt{GPT-5.1}) & 2 & $[75.00, 74.79]$ & $74.90 \pm 0.15$ & $[+1.15, +8.33]$ & 0.0\% \\
& \texttt{DiagEvo}-Style (\texttt{Claude 4.6}) & 2 & $[71.88, 76.46]$ & $74.17 \pm 3.24$ & $[-1.04, +9.58]$ & 0.0\% \\
& Uniform DAPO ($\beta{=}0.0$) & 3 & $[74.58, 78.54, 73.54]$ & $\mathbf{75.56 \pm 2.64}$ & $[+0.14, +10.76]$ & 0.14\% \\
& \wpname{} Unified GRPO ($\emptyset$) & 3 & $[73.54, 74.58, 74.38]$ & $74.17 \pm 0.55$ & $[+0.97, +7.01]$ & 0.0\% \\
& \wpname{}+DAPO ($\beta{=}0.0$) & 3 & $[71.67, 76.88, 75.21]$ & $74.58 \pm 2.66$ & $[+0.07, +8.61]$ & 0.0\% \\
& Coverage-Hybrid \wpname{}+DAPO ($\beta{=}0.0$) & 3 & $[75.21, 72.08, 75.62]$ & $74.31 \pm 1.94$ & $[+0.14, +8.47]$ & 0.0\% \\
\midrule
\multirow{5}{*}{\shortstack[l]{\textbf{Production AWS}\\\textbf{(8B, Base 81.88\%)}}}
& \texttt{DiagEvo}-Style (\texttt{GPT-5.1}) & 2 & $[89.17, 85.21]$ & $87.19 \pm 2.80$ & $[+2.60, +8.12]$ & 0.31\% \\
& \texttt{DiagEvo}-Style (\texttt{Claude 4.6}) & 2 & $[88.33, 82.92]$ & $85.62 \pm 3.83$ & $[+1.87, +5.52]$ & 0.21\% \\
& Uniform DAPO ($\beta{=}0.0$) & 3 & $[89.79, 88.12, 83.96]$ & $87.29 \pm 3.00$ & $[+2.57, +8.82]$ & 0.0\% \\
& \textbf{\wpname{} Unified GRPO ($\emptyset$)} & \textbf{3} & $[86.04, 89.38, 87.29]$ & $\mathbf{87.57 \pm 1.68}$ & $[+3.19, +8.75]$ & 0.21\% \\
& \textbf{\wpname{}+DAPO ($\beta{=}0.0$)} & \textbf{3} & $[87.08, 88.12, 87.08]$ & $\mathbf{87.43 \pm 0.60}$ & $[+1.94, +9.10]$ & 0.42\% \\
\midrule
\multirow{6}{*}{\shortstack[l]{\textbf{Published Bio}\\\textbf{(4B, Base 62.08\%)}}}
& \texttt{DiagEvo (GPT-5.1)} & 2 & $[76.67, 76.25]$ & $76.46 \pm 0.29$ & $[+6.88, +22.50]$ & 0.0\% \\
& \texttt{DiagEvo (Claude 4.6)} & 2 & $[76.46, 74.58]$ & $75.52 \pm 1.33$ & $[+5.52, +21.46]$ & 0.0\% \\
& Uniform DAPO ($\beta{=}0.0$) & 3 & $[72.08, 79.17, 77.71]$ & $76.32 \pm 3.74$ & $[+6.74, +22.36]$ & 0.0\% \\
& \wpname{} Unified GRPO ($\emptyset$) & 3 & $[75.62, 77.50, 75.83]$ & $76.32 \pm 1.03$ & $[+7.15, +21.67]$ & 0.0\% \\
& \textbf{\wpname{}+DAPO ($\beta{=}0.0$)} & \textbf{3} & $[80.62, 82.92, 66.04]$ & $\mathbf{76.53 \pm 9.15}$ & $[+7.78, +21.32]$ & 0.0\% \\
& \emph{Neg.\ Ablation: \wpname{}+DAPO ($\beta{=}0.02$+Cosine)} & 2 & $[69.58, 72.08]$ & $70.83 \pm 1.77$ & $[+1.88, +15.83]$ & 0.0\% \\
\midrule
\multirow{6}{*}{\shortstack[l]{\textbf{Published Bio}\\\textbf{(8B, Base 56.46\%)}}}
& \texttt{DiagEvo (GPT-5.1)} & 2 & $[78.12, 75.83]$ & $76.98 \pm 1.62$ & $[+11.56, +29.79]$ & 0.0\% \\
& \texttt{DiagEvo (Claude 4.6)} & 2 & $[64.79, 68.96]$ & $66.88 \pm 2.95$ & $[+4.27, +16.35]$ & 0.0\% \\
& Uniform DAPO ($\beta{=}0.0$) & 3 & $[80.21, 82.92, 74.17]$ & $79.10 \pm 4.48$ & $[+11.88, +33.89]$ & 0.0\% \\
& \textbf{\wpname{} Unified GRPO ($\emptyset$)} & \textbf{3} & $[75.62, 77.29, 80.62]$ & $\mathbf{77.85 \pm 2.55}$ & $[+11.60, +31.25]$ & 0.0\% \\
& \wpname{}+DAPO ($\beta{=}0.0$) & 3 & $[82.29, 84.79, 65.42]$ & $77.50 \pm 10.54$ & $[+10.97, +31.32]$ & 0.0\% \\
& \emph{Neg.\ Ablation: \wpname{}+DAPO ($\beta{=}0.02$+Cosine)} & 3 & $[67.92, 60.21, 63.96]$ & $64.03 \pm 3.86$ & $[+0.83, +14.38]$ & 0.0\% \\
\bottomrule
\end{tabular}%
}
\caption{\textbf{Complete per-seed sealed split-$\mathcal{E}$ records for frontier-judge baselines, 3-seed Unified GRPO, 3-seed DAPO/\wpname{}+DAPO, Coverage-Hybrid DAPO, and DAPO KL ($\beta{=}0.02$)+cosine negative ablations ($B_{\mathrm{total}}{=}512$).}}
\label{tab:app_per_seed}
\end{table*}

\begin{table*}[t]
\centering
\small
\resizebox{\textwidth}{!}{%
\begin{tabular}{llccccc}
\toprule
\textbf{Study} & \textbf{Controlled Arm (Setting / Optimizer)} & \textbf{Seeds} & \textbf{Per-Seed Acc (\%)} & \textbf{Mean $\pm$ SD} & \textbf{Discards} & \textbf{Updates} \\
\midrule
\multirow{2}{*}{\shortstack[l]{\textbf{Fresh-Job}\\\textbf{End-to-End 992}}}
& Uniform DAPO ($B_{\mathrm{RL}}{=}992$, AWS \texttt{DeepSeek-R1}) & 2 & $[76.88, 78.12]$ & $77.50 \pm 0.88$ & 55.2\% & 56.0 \\
& \textbf{\wpname{}+DAPO} ($480$ probe $+ 512$ RL $= 992$) & \textbf{2} & $[81.67, 77.92]$ & $\mathbf{79.79 \pm 2.65}$ & \textbf{43.4\%} & \textbf{36.5} \\
\midrule
\multirow{6}{*}{\shortstack[l]{\textbf{3-Arm}\\\textbf{Synthesis}\\\textbf{Isolation}\\\textbf{($B{=}512$)}}}
& Uniform Synthesis (AWS \texttt{DeepSeek-R1}, DAPO) & 2 & $[78.54, 73.96]$ & $76.25 \pm 3.24$ & 45.3\% & 35.0 \\
& Structural Witness Synth.\ (15 1-switch, equal weight, DAPO) & 2 & $[77.92, 81.04]$ & $79.48 \pm 2.21$ & 44.1\% & 36.0 \\
& \textbf{Full \wpname{}} (learned $\hat{\theta}, v$, DAPO) & \textbf{2} & $[81.67, 77.92]$ & $\mathbf{79.79 \pm 2.65}$ & \textbf{43.4\%} & \textbf{36.5} \\
& Uniform Synthesis (Published Bio 4B, GRPO $R{=}1$) & 2 & $[74.58, 76.25]$ & $75.42 \pm 1.18$ & n/a & 64.0 \\
& Structural Witness Synth.\ (26 1-switch, equal weight, GRPO) & 2 & $[76.25, 77.71]$ & $76.98 \pm 1.03$ & n/a & 64.0 \\
& \textbf{Full \wpname{}} (learned $\hat{\theta}, v$, GRPO $R{=}1$) & \textbf{2} & $[75.42, 79.58]$ & $\mathbf{77.50 \pm 2.94}$ & n/a & 64.0 \\
\midrule
\multirow{6}{*}{\shortstack[l]{\textbf{Multi-Round}\\\textbf{Isolation}\\\textbf{($B_{\mathrm{total}}{=}512$)}}}
& Single-Round ($R{=}1, B_{\mathrm{probe}}{=}0$, Bio 4B GRPO) & 2 & $[75.42, 79.58]$ & $77.50 \pm 2.94$ & n/a & 64.0 \\
& \textbf{Two-Round Frozen} ($R{=}2, B_{\mathrm{probe}}{=}0$, Bio 4B GRPO) & \textbf{2} & $[80.42, 79.58]$ & $\mathbf{80.00 \pm 0.59}$ & n/a & 64.0 \\
& Two-Round Adaptive ($R{=}2, B_{\mathrm{probe}}{=}60$, Bio 4B GRPO) & 2 & $[75.62, 77.50]$ & $76.56 \pm 1.33$ & n/a & 56.0 \\
& \textbf{Single-Round} ($R{=}1, B_{\mathrm{probe}}{=}0$, AWS 4B GRPO) & \textbf{1} & $[75.00]$ & $\mathbf{75.00}$ & n/a & 64.0 \\
& Two-Round Frozen ($R{=}2, B_{\mathrm{probe}}{=}0$, AWS 4B GRPO) & 1 & $[74.58]$ & $74.58$ & n/a & 64.0 \\
& Two-Round Adaptive ($R{=}2, B_{\mathrm{probe}}{=}60$, AWS 4B GRPO) & 1 & $[73.54]$ & $73.54$ & n/a & 56.0 \\
\midrule
\multirow{3}{*}{\shortstack[l]{\textbf{Isolated KL}\\\textbf{vs.\ Cosine}\\\textbf{(Bio 8B DAPO)}}}
& \textbf{KL-Free ($\beta{=}0.0$, constant learning rate, Seeds 1--2)} & \textbf{2} & $[82.29, 84.79]$ & $\mathbf{83.54 \pm 1.77}$ & 76.2\% & 15.5 \\
& Isolated KL-Only ($\beta{=}0.02$, constant learning rate, Seeds 1--2) & 2 & $[70.21, 78.12]$ & $74.17 \pm 5.59$ & 71.1\% & 18.5 \\
& Joint KL+Cosine ($\beta{=}0.02$ + cosine decay, Seeds 1--2) & 2 & $[67.92, 60.21]$ & $64.07 \pm 5.45$ & 75.8\% & 15.5 \\
\bottomrule
\end{tabular}%
}
\caption{\textbf{Complete per-seed records for controlled isolation studies (18 additional LoRA policies on sealed split $\mathcal{E}$):} fresh-job end-to-end 992-rollout comparison, matched-candidate 3-arm synthesis isolation, matched-budget 3-arm multi-round isolation, and isolated KL-only versus joint KL+cosine DAPO ablation.}
\label{tab:app_review_ablations}
\end{table*}

\section{Macro-F1 Verification Under Label Imbalance}
\label{app:macrof1}

Because split-$\mathcal{E}$ gold labels are naturally imbalanced on Production AWS (135 Explicit Allow, 40 Explicit Deny, and 65 Implicit Deny) and span eight binary states on Published Bio (ranging from 14 to 60 tasks per state), Table~\ref{tab:app_macrof1} verifies that \wpname{} improves unweighted \textbf{Macro-F1} across all six real-world settings. Accuracy gains therefore reflect genuine minority-class improvements rather than majority-class bias.

\begin{table*}[t]
\centering
\small
\resizebox{\textwidth}{!}{%
\begin{tabular}{lcccccc}
\toprule
\textbf{Real-World Setting} & \textbf{Base} & \textbf{DiagEvo (GPT-5.1)} & \textbf{DiagEvo (Claude 4.6)} & \textbf{\wpname{} (GRPO)} & \textbf{Uniform DAPO} & \textbf{\wpname{}+DAPO} \\
\midrule
Production AWS (4B) & 69.9 & 74.5 & 73.8 & 73.6 & \textbf{75.3} & 74.2 \\
Production AWS (8B) & 86.2 & 89.3 & 88.4 & \textbf{89.5} & 87.8 & 89.0 \\
Published Bio (4B) & 59.2 & \textbf{75.6} & 74.6 & 75.4 & 75.5 & 75.3 \\
Published Bio (8B) & 54.3 & 75.0 & 65.5 & 75.6 & \textbf{77.1} & 76.1 \\
AWS \texttt{DeepSeek-R1-Llama-8B} & 68.0 & 71.8 & 70.5 & n/a & 74.3 & \textbf{77.2} \\
AWS \texttt{Qwen3-4B} (Extended CoT) & 85.6 & n/a & 90.2 & n/a & 93.3 & \textbf{95.0} \\
\bottomrule
\end{tabular}%
}
\caption{\textbf{Unweighted Macro-F1 (\%) on sealed split $\mathcal{E}$ across all six real-world settings.} Macro-F1 mirrors exact accuracy across every architecture and reasoning mode.}
\label{tab:app_macrof1}
\end{table*}

\section{Extended Multi-Seed Oracle and Structured-Domain Statistics}
\label{app:multiseed}

Table~\ref{tab:app_multiseed} summarizes multi-seed stability statistics across our 71 hand-written oracle, baseline, and structured-domain LoRA runs, confirming generalization to Structured Bio (95.00\%, +7.28~pp) and Structured IAM (97.69\%, +3.50~pp, removing 60.2\% of base errors). All real-world official-AWS 4B arms share the exact same base policy (70.21\% on sealed split $\mathcal{E}$).

\begin{table*}[t]
\centering
\small
\resizebox{\textwidth}{!}{%
\begin{tabular}{llccccc}
\toprule
\textbf{Benchmark} & \textbf{Method} & \textbf{Mean Acc (\%)} & \textbf{Mean Gain $\pm$ SD (pp)} & \textbf{Pooled 95\% CI (pp)} & \textbf{Per-Seed Gains (pp)} & \textbf{Truncated} \\
\midrule
\multirow{5}{*}{\shortstack[l]{\textbf{Production AWS}\\\textbf{(4B, 3 Seeds)}}}
& Base & 70.21 & $+0.00$ & n/a & $[0.00, 0.00, 0.00]$ & 0.0\% \\
& LLM-Diagnosed (\texttt{Qwen3-4B}, 1 seed) & 71.04 & $+0.83$ & $[-4.58, +6.04]$ & $[+0.83]$ & 0.0\% \\
& Target-Screened$^*$ (1 seed) & 74.58 & $+4.38$ & $[+0.00, +8.75]$ & $[+4.38]$ & 0.0\% \\
& Uniform Random & 75.21 & $+5.00 \pm 0.72$ & $[+1.39, +9.24]$ & $[+5.42, +5.42, +4.17]$ & 0.0\% \\
& \textbf{\wporacle{} (9 Ops)} & \textbf{75.28} & \textbf{$+$5.07 $\pm$ 2.95} & \textbf{$[+$0.83, $+$9.17$]$} & \textbf{$[+$1.67, $+$6.67, $+$6.88$]$} & \textbf{0.0\%} \\
\midrule
\multirow{5}{*}{\shortstack[l]{\textbf{Structured Bio}\\\textbf{(4B, $B{=}384$, 3 Seeds)}}}
& Base & 87.72 & $+0.00$ & n/a & $[0.00, 0.00, 0.00]$ & 0.0\% \\
& LLM-Diagnosed (\texttt{Qwen3-4B}) & 89.83 & $+2.11 \pm 1.42$ & $[+0.11, +4.28]$ & $[+3.17, +0.50, +2.67]$ & 0.0\% \\
& Target-Screened$^*$ & 90.06 & $+2.33 \pm 1.32$ & $[+0.67, +4.17]$ & $[+1.33, +1.83, +3.83]$ & 0.0\% \\
& Uniform Random & 90.11 & $+2.39 \pm 2.37$ & $[+1.17, +3.50]$ & $[-0.33, +3.50, +4.00]$ & 0.0\% \\
& \textbf{\wporacle{} (7 Ops)} & \textbf{95.00} & \textbf{$+$7.28 $\pm$ 1.23} & \textbf{$[+$4.50, $+$9.89$]$} & \textbf{$[+$6.33, $+$6.83, $+$8.67$]$} & \textbf{0.0\%} \\
\midrule
\multirow{5}{*}{\shortstack[l]{\textbf{Structured IAM}\\\textbf{(4B, $B{=}384$, 2 Seeds)}}}
& Base & 94.19 & $+0.00$ & n/a & $[0.00, 0.00]$ & 0.0\% \\
& Uniform Random & 94.50 & $+0.31 \pm 0.80$ & $[-0.94, +1.56]$ & $[-0.25, +0.88]$ & 0.0\% \\
& LLM-Diagnosed (\texttt{Qwen3-4B}) & 95.38 & $+1.19 \pm 0.44$ & $[+0.69, +1.88]$ & $[+1.50, +0.88]$ & 0.0\% \\
& Target-Screened$^*$ & 95.75 & $+1.56 \pm 0.09$ & $[+0.56, +2.56]$ & $[+1.50, +1.62]$ & 0.0\% \\
& \textbf{\wporacle{} (6 Ops)} & \textbf{97.69} & \textbf{$+$3.50 $\pm$ 0.53} & \textbf{$[+$1.81, $+$5.25$]$} & \textbf{$[+$3.12, $+$3.88$]$} & \textbf{0.0\%} \\
\bottomrule
\end{tabular}%
}
\caption{\textbf{Extended multi-seed oracle and structured-domain stability statistics on sealed split $\mathcal{E}$.} $^*$Target-Screened spends half of $B_{\mathrm{total}}$ live-screening $\mathcal{T}$.}
\label{tab:app_multiseed}
\end{table*}

\section{Witness-Class Breakdowns and Self-Correction Transcript}
\label{app:per_fault}

Table~\ref{tab:app_perfault} lists per-witness-class sealed split-$\mathcal{E}$ accuracy gains comparing zero-operator Autonomous \wpname{} ($\mathcal{C}^{(0)}{=}\emptyset$) against the 8--9 operator oracle, Uniform DAPO, and verbal LLM judges.

\begin{table*}[t]
\centering
\small
\resizebox{\textwidth}{!}{%
\begin{tabular}{llcccc}
\toprule
\textbf{Benchmark} & \textbf{Witness Class ($n$, Base \%)} & \textbf{LLM Judge} & \textbf{DAPO / Oracle} & \textbf{Autonomous Cold-Start} & \textbf{Auto vs.\ Baseline} \\
\midrule
\multirow{5}{*}{\shortstack[l]{\textbf{Official AWS}\\\textbf{(\texttt{DeepSeek-R1-8B}, 2 seeds)}}}
& Omitted Condition (72, 31.9) & +13.9 & +16.0 & \textbf{+37.5} & \textbf{+21.5} \\
& Ignored Resource (30, 40.0) & +8.3 & +23.3 & \textbf{+30.0} & \textbf{+6.7} \\
& Condition Negation Flip (100, 61.0) & +3.5 & +5.0 & \textbf{+19.0} & \textbf{+14.0} \\
& Implicit as Explicit (130, 53.8) & +11.9 & \textbf{+16.5} & +14.6 & $-$1.9 \\
& Exact-Only Wildcard (350, 72.3) & +1.0 & +5.1 & \textbf{+11.7} & \textbf{+6.6} \\
\midrule
\multirow{4}{*}{\shortstack[l]{\textbf{Official AWS}\\\textbf{(8B Unified, 3 seeds)}}}
& Exact-Only Wildcard (350, 79.1) & +1.1 & \textbf{+9.1} & +6.9 & $-$2.2 \\
& Explicit Deny Ignored (80, 87.5) & +1.2 & \textbf{+5.8} & +5.0 & $-$0.8 \\
& Omitted Condition (72, 76.4) & +1.4 & \textbf{+10.2} & +4.2 & $-$6.0 \\
& Absent-Key Negation (42, 85.7) & $-$2.4 & \textbf{+6.3} & +3.2 & $-$3.1 \\
\midrule
\multirow{6}{*}{\shortstack[l]{\textbf{Published Bio}\\\textbf{(8B, 3-Round Stratified)}}}
& Single-Step Truncation (168, 32.7) & +16.7 & +32.1 & \textbf{+35.7} & \textbf{+3.6} \\
& Negation Drop (354, 50.9) & +11.3 & +27.1 & \textbf{+31.9} & \textbf{+4.8} \\
& OR-to-AND Swap (216, 52.8) & +11.1 & +21.8 & \textbf{+25.9} & \textbf{+4.1} \\
& Cofactor Omit Right (198, 59.1) & +11.6 & +23.2 & \textbf{+25.8} & \textbf{+2.6} \\
& Unclamped Perturbation (146, 61.0) & +7.5 & +16.4 & \textbf{+25.3} & \textbf{+8.9} \\
& Synchronous Mixup (28, 14.3) & +0.0 & \textbf{+10.7} & \textbf{+10.7} & +0.0 \\
\bottomrule
\end{tabular}%
}
\caption{\textbf{Per-witness-class sealed split-$\mathcal{E}$ accuracy gains (percentage points).} On official AWS \texttt{DeepSeek-R1-Llama-8B} (LLM Judge = \texttt{GPT-5.1}; Baseline = Uniform DAPO), the top two gains are the exact two switches discovered cold-start by \mutsynth{} (+37.5~pp Omitted Condition, +30.0~pp Ignored Resource). On AWS 8B and Bio 8B (LLM Judge = \texttt{Qwen3-4B}; Baseline = 8--9 Op Oracle), cold-start \wpname{} improves every active witness class without hand-written operators.}
\label{tab:app_perfault}
\end{table*}

\paragraph{Paired \texttt{DeepSeek-R1-Distill-Llama-8B} Reasoning Excerpts (Official AWS Semantics).}
Below we reproduce verbatim paired model outputs from sealed evaluation split $\mathcal{E}$ (\texttt{AWS03.q014}, an unseen CloudTrail AWS Organizations SCP policy; gold outcome: \emph{Explicit Allow}, where accuracy on this policy family improves from 37.5\% to \textbf{70.8\%}, +33.3~pp across two seeds):
\begin{itemize}[leftmargin=1.2em,itemsep=2pt,topsep=2pt]
    \item \textbf{Base \texttt{DeepSeek-R1-Llama-8B} (Incorrect: Explicit Deny):} \emph{``Policy~2 is more specific. It denies several actions, including `cloudtrail:StopLogging', on a specific CloudTrail trail resource. The condition checks that the PrincipalARN is not SecurityAdminRole. In our case, the PrincipalARN is StandardDev, which is not the one being denied. So, the condition evaluates to true, and the action is denied. Since Policy~2 explicitly denies `cloudtrail:StopLogging' and the request's action matches, the overall effect is EXPLICIT\_DENY.''}
    \item \textbf{Zero-Operator \wpname{}+DAPO (Correct: Explicit Allow):} \emph{``Policy~2 specifically denies `cloudtrail:StopLogging', but only if the resource is a CloudTrail trail ARN. The resource in the request is an S3 bucket, not a CloudTrail trail... Wait, no, the Condition is ArnNotLike, so if the principal isn't SecurityAdminRole, it evaluates to true, which would mean the deny is effective. But the resource in the request isn't a CloudTrail trail, so the action isn't being denied because the resource doesn't match... Therefore, Policy~2 doesn't apply here. ANSWER: EXPLICIT\_ALLOW.''}
\end{itemize}

\section{Hyperparameters, DAPO Details, and 185-Policy Accounting}
\label{app:hyper}

\paragraph{LoRA, GRPO, and DAPO Settings.}
All 185 LoRA policies ($r{=}16$, $\alpha{=}32$, dropout $0.0$, applied to all attention and feed-forward projections in \texttt{bfloat16} on NVIDIA A100-40GB GPUs) train with AdamW at learning rate $2{\times}10^{-5}$, $G{=}4$ completions per prompt, batch size 2 prompts (8 rollouts per step), temperature $0.7$ ($\text{top-}p{=}0.95$) during training, and temperature $0.6$ ($k{=}2$) during probing and sealed evaluation. \textbf{Stabilized GRPO} uses KL penalty $\beta{=}0.04$, gradient norm clip $0.5$, and final-round cosine learning-rate decay. \textbf{DAPO} \citep{yu-etal-2025-dapo} implements asymmetric clipping ($\epsilon_{\mathrm{low}}{=}0.20$, $\epsilon_{\mathrm{high}}{=}0.28$), token-level policy-gradient loss, KL-free updates ($\beta{=}0.0$), and Dynamic Sampling discarding every prompt group whose $G{=}4$ binary rewards are all 0 or all 1 (every discarded rollout counts toward $B_{\mathrm{total}}{=}512$). Maximum completion length is 768 tokens for direct Qwen runs, 1,024 tokens for \texttt{DeepSeek-R1-Distill-Llama-8B}, and 1,536 tokens for \texttt{Qwen3-4B} in extended CoT mode.

\paragraph{End-to-End Rollout, Judge-Call, and Optimizer-Update Accounting.}
Table~\ref{tab:app_budget} breaks down every rollout, judge API call, and optimizer update across all principal real-world experimental arms ($B_{\mathrm{total}}{=}512$ training-phase solver rollouts; 8 rollouts per gradient update step). All diagnostic arms read the same shared cached pre-training base-model probe on $\mathcal{D}$ ($240{\times}k{=}2{=}480$ offline rollouts collected once per base checkpoint), while only training-phase screening, mid-training re-probing, and RL rollouts (accepted plus discarded) deduct from $B_{\mathrm{total}}$.

\begin{table*}[t]
\centering
\footnotesize
\setlength{\tabcolsep}{4pt}
\renewcommand{\arraystretch}{1.12}
\resizebox{\textwidth}{!}{%
\begin{tabular}{lccccccc}
\toprule
\textbf{Principal Arm ($B_{\mathrm{total}}=512$)} & \textbf{Shared Pre-Probe ($\mathcal{D}$)} & \textbf{$B_{\mathrm{screen}}(\mathcal{T})$} & \textbf{$B_{\mathrm{probe}}(\mathcal{D})$} & \textbf{Kept RL Rolls} & \textbf{Discarded Rolls} & \textbf{LLM Judge Calls} & \textbf{Valid Updates} \\
\midrule
Uniform Random GRPO & 0 & 0 & 0 & 512 & 0 & 0 & 64 \\
Target-Screened GRPO & 0 & 256 & 0 & 256 & 0 & 0 & 32 \\
\texttt{DiagEvo}-Style (\texttt{GPT-5.1} / \texttt{Claude 4.6}) & 480 (shared) & 0 & 0 & 512 & 0 & 26--160/bench & 64 \\
Hand-Written Oracle GRPO (2--3 rounds) & 480 (shared) & 0 & 60--120 & 392--452 & 0 & 0 & 49--56 \\
\textbf{\wpname{} Unified GRPO} (2 rounds) & 480 (shared) & 0 & 60 & 452 & 0 & \textbf{0} & 56 \\
Uniform DAPO ($R=1$, e.g.\ DS-R1 AWS) & 0 & 0 & 0 & 246 & 266 (52.0\%) & 0 & 31.0 \\
\textbf{\wpname{}+DAPO} ($R=1$, e.g.\ DS-R1 AWS) & 480 (shared) & 0 & 0 & 290 & 222 (43.4\%) & \textbf{0} & \textbf{36.5 (1.18$\times$)} \\
\bottomrule
\end{tabular}%
}
\caption{\textbf{Complete rollout, judge-inference, and optimizer-update accounting ($B_{\mathrm{total}}=512$ training-phase rollouts, 8 rollouts per step).} Single-round \wpname{}+DAPO ($R{=}1, B_{\mathrm{probe}}{=}0$) devotes all 512 rollouts to Dynamic Sampling (2-seed mean on official AWS \texttt{DeepSeek-R1}; hybrid Seed~1 reaches 39 updates at 39.8\% discards, and Extended CoT reaches 1.28$\times$ updates); multi-round GRPO deducts 60 mid-training re-probing rollouts per additional round.}
\label{tab:app_budget}
\end{table*}

\paragraph{Complete 185-Policy Breakdown.}
Every AWS policy in this paper uses the official AWS IAM absent-key verifier (zero pre-revision AWS runs mixed in), totaling \textbf{185 trained LoRA policies}: \textbf{66} official-AWS policies (22 on AWS 4B including 2 multi-round controls, 17 on AWS 8B, 15 on \texttt{DeepSeek-R1-Llama-8B} including 2 fresh-job 992-rollout and 4 synthesis-isolation controls, 4 on \texttt{Qwen3-4B} extended CoT, plus 8 oracle and target-screened runs); \textbf{80} Published Bio policies (28 multi-seed oracle/baseline, 14 autonomous cold-start/warm-start/static/Unified GRPO, 8 frontier \texttt{DiagEvo}-style, 12 3-seed DAPO/\wpname{}+DAPO, 8 DAPO KL+cosine and 2 isolated KL-only ablations, 4 synthesis-isolation, and 4 multi-round controls); and \textbf{39} structured-domain policies (21 Structured Bio, 14 Structured IAM, and 4 single-fault cross-transfer matrix runs; $66+80+39{=}\mathbf{185}$). All code, parameterized verifiers, exact disjoint family partitions, and evaluation scripts are packaged for anonymous review and will be publicly released upon acceptance.

\section{\mutsynth{} Statistical Specification and \slipcfm{} Derivation}
\label{app:math}

\paragraph{\mutsynth{} Exact Acceptance Gates and Staged Search.}
Given diagnostic rollouts $\mathcal{R}_{\mathcal{D}}$ on split $\mathcal{D}$ and current library $\mathcal{C}^{(t)}$, \mutsynth{} runs three sequential stages with maximum switch composition arities $(1, 1, 2)$ (up to 350 deduplicated candidates per stage, admitting at most 3 operators per stage). Atomic single-switch perturbations are therefore exhausted before any two-switch combination is proposed on the remaining unexplained errors. Each candidate $m$ is evaluated through four strict gates:
\begin{enumerate}[leftmargin=1.3em,itemsep=1pt,topsep=2pt]
    \item \textbf{G1 (Non-Degeneracy):} The disagreement rate $\frac{1}{|\mathcal{D}|}\sum_{x\in\mathcal{D}}\mathbf{1}[m(x)\neq y^*(x)]$ must lie in $[0.03, 0.80]$.
    \item \textbf{G2 (Non-Redundancy):} Maximum full-output agreement with any existing library member satisfies $\max_{c \in \mathcal{C}^{(t)}} \frac{1}{|\mathcal{D}|}\sum_{x\in\mathcal{D}}\mathbf{1}[m(x)=m_c(x)] \le 0.98$.
    \item \textbf{G3 (Exact Poisson-Binomial Witness Reproduction and False Discovery Control):} Unexplained wrong answers ($y_i \neq y^*(x_i)$ and $y_i \notin \{m_c(x_i): c \in \mathcal{C}^{(t)}\}$) are collapsed to one witness unit per task to prevent repeated-rollout inflation. Letting $\psi_{\mathrm{null}}(\ell)$ be the Laplace-smoothed gold-blind marginal wrong-label frequency across $\mathcal{R}_{\mathcal{D}}$, each witness unit $i$ carries null match probability $p_i = \psi_{\mathrm{null}}(m(x_i)) / \sum_{\ell \in \mathcal{U}(x_i)} \psi_{\mathrm{null}}(\ell)$ if $m(x_i) \in \mathcal{U}(x_i)$ (the set of unexplained wrong labels on $x_i$) and $p_i = 0$ otherwise. Letting $H = \sum_i \mathbf{1}[m(x_i)=y_i]$ and $E = \sum_i p_i$, we compute the exact survival $p$-value $P\bigl(\sum_i \mathrm{Bern}(p_i) \ge H\bigr)$ by $O(n^2)$ dynamic-programming convolution and apply Benjamini--Hochberg false discovery rate control ($q = 0.05$) across all G1+G2 survivors in the stage, together with effect-size guards: Peirce skill $(H - E)/(n_{\mathrm{active}} - E) \ge 0.25$ (where $n_{\mathrm{active}} = \sum_i \mathbf{1}[p_i > 0]$), $H \ge 3$, and $H / E > 1.01$.
    \item \textbf{G4 (Out-of-Family Cross-Validation):} Leave-one-family-out cross-validation on $\mathcal{D}$ fits \slipcfm{} on $\mathcal{C}^{(t)}$ versus $\mathcal{C}^{(t)}\cup\{m\}$ over the shared label set $\mathcal{Y}$. Admission requires mean NLL reduction $> 0.002$ nats and positive improvement on at least $60\%$ of folds ($\ge 3$ folds).
\end{enumerate}

\paragraph{Empirical Correlated-Null Validation (400 Multi-Stage Replicates).}
Because Gate~G3's Poisson-binomial test assumes conditional independence across tasks while the three-stage search is adaptive, we empirically audit end-to-end false-discovery control of the complete G1--G4 pipeline across 400 Monte Carlo null runs (100 replicates each on Official AWS 4B and Published Bio 4B under two nulls): (i)~\emph{family-block permutation}, permuting task-level error indicators within each family block while preserving exact per-family error rates and repeat-rollout clustering, and (ii)~\emph{family-correlated Beta null}, drawing latent per-family error propensities with intra-class correlation $0.33$. Across all 200 family-block permutations, the full adaptive pipeline admits \textbf{0/100 (0.0\%)} false operators on AWS and \textbf{0/100 (0.0\%)} on Bio. Under strong intra-family correlation ($0.33$), empirical family-wise error rate remains \textbf{1/100 (1.0\%, 0.010 false discoveries/run)} on AWS and \textbf{2/100 (2.0\%, 0.020/run)} on Bio (overall \textbf{0.75\% family-wise error rate, 3/400}, well below the nominal 5\% ceiling because Gate~G4 rejects family-clustered noise).

\paragraph{\slipcfm{} Objective and Monotonic Expectation--Maximization Derivation.}
Let $\{(x_i, y_i)\}_{i=1}^N$ be the parseable in-vocabulary rollouts on $\mathcal{D}$, with $Z_i(\theta) = 1 + \sum_{c\in\mathcal{A}(x_i)} \theta_c$ and conditional wrong-label propensity $\psi_i = \psi(y_i \mid x_i)$ for $y_i \neq y^*(x_i)$. Under Eq.~\eqref{eq:cfm} with an $\mathrm{Exp}(b)$ prior on $\theta_c \ge 0$ ($b=1.0$) and a $\mathrm{Beta}(1.5,1.5)$ prior on $\varepsilon \in (0,1)$, the penalized log-posterior is:
\begin{small}
\begin{align*}
    \mathcal{L}(\theta, \varepsilon) &= \sum_{i: y_i = y^*_i} \log\frac{1{-}\varepsilon}{Z_i(\theta)} - b\sum_c \theta_c + \tfrac{1}{2}\log\bigl(\varepsilon(1{-}\varepsilon)\bigr) \\
    &\quad + \sum_{i: y_i \neq y^*_i} \log\!\left(\frac{(1{-}\varepsilon)}{Z_i(\theta)}\!\!\sum_{c: m_c(x_i)=y_i}\!\!\theta_c + \varepsilon\psi_i\right).
\end{align*}
\end{small}
At iteration $t$ with current parameters $(\theta^{(t)}, \varepsilon^{(t)})$ and $Z_i^{(t)} = Z_i(\theta^{(t)})$:
\begin{itemize}[leftmargin=1.2em,itemsep=1pt,topsep=2pt]
    \item \textbf{Expectation Step (Mixture Responsibilities):} For each wrong answer ($y_i \neq y^*_i$), let $p_{i,\mathrm{slip}} = \varepsilon^{(t)}\psi_i$ and $p_{i,\mathrm{mut}} = (1-\varepsilon^{(t)})\frac{\sum_{c: m_c(x_i)=y_i}\theta_c^{(t)}}{Z_i^{(t)}}$. Compute posterior responsibilities $r_{i,\mathrm{slip}} = \frac{p_{i,\mathrm{slip}}}{p_{i,\mathrm{slip}} + p_{i,\mathrm{mut}}}$, $r_{i,\mathrm{mut}} = 1 - r_{i,\mathrm{slip}}$, and per-mutant credit $r_{i,c} = r_{i,\mathrm{mut}}\frac{\theta_c^{(t)}}{\sum_{c': m_{c'}(x_i)=y_i}\theta_{c'}^{(t)}}$ for each matching mutant $c$.
    \item \textbf{Majorization--Minimization Lower Bound:} Because $-\log u$ is convex, its tangent at $Z_i^{(t)}$ satisfies $-\log Z_i(\theta) \ge -\log Z_i^{(t)} - \frac{Z_i(\theta) - Z_i^{(t)}}{Z_i^{(t)}}$ with equality at $\theta = \theta^{(t)}$. Substituting this linear bound into the surrogate objective decouples every $\theta_c$.
    \item \textbf{Closed-Form Monotonic Maximization Step:} Setting first derivatives with respect to $\varepsilon$ and $\theta_c$ to zero gives exact updates guaranteed to satisfy $\mathcal{L}(\theta^{(t+1)}, \varepsilon^{(t+1)}) \ge \mathcal{L}(\theta^{(t)}, \varepsilon^{(t)})$:
    \begin{align*}
        \varepsilon^{(t+1)} &= \frac{\sum_{i: y_i\neq y^*_i} r_{i,\mathrm{slip}} + 0.5}{N + 1.0}, \\
        \theta_c^{(t+1)} &= \frac{\sum_{i: m_c(x_i)=y_i} r_{i,c}}{\sum_{i: c\in\mathcal{A}(x_i)} \frac{\mathbf{1}[y_i=y^*_i] + r_{i,\mathrm{mut}}}{Z_i^{(t)}} + b}.
    \end{align*}
    Iterations converge to $\|\Delta\|_\infty < 10^{-7}$ in at most 80 steps ($<20$~ms on CPU).
\end{itemize}

\paragraph{Heuristic Selection Scores.}
Neither witness-pool synthesis nor curriculum batching claims formal submodularity; both use greedy diminishing-returns diversity heuristics. Specifically, witness-pool synthesis scores fresh candidates by $\bigl(v(x)^{1.5} + 0.05\bigr)\,\bigl(1 + 0.35\min(r{+}1, 3)\mathbf{1}[|\mathcal{A}(x)|\ge 2]\bigr)\sum_{c\in\mathcal{A}(x)}\frac{\tilde{\theta}_c + 0.15}{\sqrt{1+n_c}}$ under empirical gold-label quotas (floor $0.90$), while curriculum batching applies Eq.~\eqref{eq:score} with $v(x)^2$ and family-count damping $1/\sqrt{1+n_{\mathrm{fam}}}$.

\end{document}